%% file: main.tex
\documentclass[preprint,12pt]{elsarticle}
\usepackage[T1]{fontenc}
\usepackage{lmodern}
\usepackage{amsmath,amssymb,graphicx,booktabs,tabularx,array,multirow,lineno}
\usepackage[letterpaper,margin=1.05in]{geometry}
\usepackage{placeins,longtable}
\usepackage[table]{xcolor}
\usepackage{url,tikz}
\usetikzlibrary{arrows.meta,positioning}
\graphicspath{{figures/}{./}}
\newcolumntype{R}[1]{>{\raggedright\arraybackslash}p{#1}}
\newcolumntype{Y}{>{\raggedright\arraybackslash}X}
\newcommand{\botrule}{\bottomrule}
\usepackage{makecell}
\usepackage{hyperref}
\hypersetup{colorlinks=true,linkcolor=blue,citecolor=blue,urlcolor=blue}
\journal{Knowledge-Based Systems}

\begin{document}
	\begin{frontmatter}
		\title{Physiological Parameter Recovery from Few-Qubit Quantum Encodings of Biosignals}
		\author[usq]{Deepak Bolleddu\corref{cor1}}\ead{deepak.bolleddu@unisq.edu.au}
		\author[usq]{Yan Li}
		\author[usq]{Prabal Datta Barua}
		\author[cu]{Edward J. Ciaccio}
		\author[usq]{U Rajendra Acharya}
		\cortext[cor1]{Corresponding author.}
		\affiliation[usq]{organization={School of Science, Engineering, and Digital Technologies, University of Southern Queensland}, city={Springfield}, country={Australia}}
		\affiliation[cu]{organization={Department of Medicine, Columbia University}, city={New York}, country={USA}}
		
		\begin{abstract}
			Quantum machine learning models for biosignals encode signal descriptors into a few qubits, but it is unclear how accurately physiological parameters can be recovered after this step. We compared five quantum encoders across voice, electrocardiography (ECG), photoplethysmography (PPG) and electroencephalography (EEG). Synthetic signals with 33 known generating parameters enabled recovery assessment. Separate analyses evaluated prediction changes on four clinical datasets. At 12 qubits, half-range product encoding kept 85\% of raw-descriptor recovery for voice and at least 95\% for ECG, PPG and EEG. Classical principal component analysis (PCA) matched to the product-state dimension bound lost at most 6\%. Angle encoding after PCA kept 33--80\%. Halving the rotation range raised mean recovery in all four signals. Moving qubits towards the vocal-tract register increased F1 and F3 recovery by 8\% and 19\% but reduced speed-quotient and return-phase recovery by 18\% and 28\% relative to equal allocation. These directions recurred on a separately generated 1,500-item test set. In angle-PCA with fixed inputs, adding controlled-Z (CZ) gates lowered mean recovery by 5--43\% relative to no CZ under the standard readout. Adjusting the observables restored no-CZ scores. Half-range product encoding changed clinical breathiness and PPG age $R^2$ by $-0.049$ (95\% paired interval $[-0.080,-0.018]$) and $-0.064$ ($[-0.127,-0.007]$), approximately 11\% below raw scores. Angle-PCA lowered these scores by 79\% and 85\%. Encoder studies should report rotation range, qubit allocation and measured observables. \href{https://github.com/DeepakBolleddu/quantum_encoding}{Code} is available online.
		\end{abstract}

	\end{frontmatter}
	
	\noindent\textbf{Highlights}
\begin{itemize}\itemsep2pt
\item Five quantum encoders were compared on 33 physiological targets in four biosignals.
\item Half-range product encoding lost at most 4\% of raw recovery in ECG, PPG and EEG.
\item Reallocating 12 voice qubits improved formants but reduced glottal recovery.
\item CZ-induced loss in angle-PCA was observable-dependent.
\item Half-range product encoding gave smaller clinical losses than angle-PCA.
\end{itemize}

\linenumbers

	\section{Introduction}
	Quantum machine learning (QML) models for biosignals must first encode a recording into a small circuit. A physiological recording can contain thousands of samples, while a circuit with a few qubits accepts a limited number of input values per encoding step. Published approaches therefore compress recordings into classical feature vectors, prepare amplitude states or upload several features through rotations \cite{schuld2021,perezsalinas2020,rajapakshe2025,hqtn2026}. Each of these steps can discard physiological information before any model is trained.

	The quantum biosignal studies in Table~\ref{tab:lit} report end-to-end task performance. Task performance shows whether a model works, but not which physiological quantities, such as glottal timing or ECG intervals, survive the encoding. Real recordings rarely provide these quantities as ground truth, so the loss caused by encoding cannot be measured on them directly.

	We address this gap with synthetic biosignals generated from physiological models with known parameters (Figure~\ref{fig:design}). Because each parameter is known, we can measure how well it is recovered from the raw descriptors and from each encoded representation, on the same test items. Table~\ref{tab:glossary} lists the 33 targets. Clinical datasets then test whether the same encoders change downstream prediction. The study asks three research questions.
	\begin{itemize}
		\item \textbf{RQ1.} How much of the recoverable physiological information does each encoder keep?
		\item \textbf{RQ2.} How do rotation range, qubit allocation and measurement choice affect our ability to recover physiological parameters after encoding?
		\item \textbf{RQ3.} Do the same losses appear in clinical prediction?
	\end{itemize}
	\input{fig_design}

	\begin{table}[!htb]
		\caption{\textbf{Physiological targets grouped by modality.} Targets are known from the generators. The last column gives examples of physiological interpretation.}\label{tab:glossary}
		\fontsize{8.8}{10}\selectfont\setlength{\tabcolsep}{3pt}\renewcommand{\arraystretch}{0.96}
		\begin{tabularx}{\linewidth}{@{}p{2.9cm}p{1.65cm}YY@{}}
			\toprule
			Parameter & Register & What it is & Physiological interpretation\\
			\midrule
			\multicolumn{4}{l}{\textit{Voice (S1)}}\\
			Open quotient, OQ & glottal source & fraction of each vibration cycle during which the vocal folds are apart & higher OQ may sound breathy and lower OQ may sound pressed\\
			Speed quotient, SQ & glottal source & duration of fold opening divided by duration of closing & skewed pulses mark pressed or strained phonation\\
			Return phase, Ta & glottal source & how abruptly the folds close at the end of a cycle & influences spectral tilt and perceived breathiness\\
			Formant F1 & vocal tract & first resonance of the vocal tract & jaw opening and vowel height\\
			Formant F3 & vocal tract & third resonance & lip rounding, tongue shape, speaker identity\\
			\midrule
			\multicolumn{4}{l}{\textit{ECG (S2)}}\\
			Heart rate & rhythm & beats per minute & brady- and tachycardia\\
			Heart-rate variability & rhythm & standard deviation of beat intervals & autonomic tone and risk associated with low HRV\\
			LF/HF ratio & rhythm & low- to high-frequency power of beat intervals & relative power in low and high frequency bands\\
			P/R, S/R, T/R amplitude & amplitude & height of the P, S and T waves relative to R & atrial enlargement, infarction, electrolyte disorders\\
			P-wave, QRS, T-wave width & intervals & duration of each wave & conduction delay, bundle-branch block, repolarisation\\
			PR phase & intervals & delay from atrial to ventricular activation & AV block\\
			QT phase & intervals & duration of ventricular depolarisation and repolarisation & long-QT, drug effects, arrhythmia risk\\
			\midrule
			\multicolumn{4}{l}{\textit{PPG (S3)}}\\
			Heart rate, HRV, LF/HF & rhythm & as for ECG, from pulse-to-pulse intervals & as for ECG\\
			Crest time & timing & time from pulse foot to systolic peak & arterial stiffness\\
			Dicrotic-notch time & timing & time from systolic peak to the notch & aortic-valve closure timing, vascular tone\\
			Systolic width & timing & width of the systolic peak at half height & vascular compliance\\
			Reflection index & amplitude & height of the reflected (diastolic) wave relative to the systolic peak & peripheral resistance, ageing of arteries\\
			Respiratory rate, modulation & amplitude & breathing frequency and its imprint on pulse amplitude & respiratory monitoring from a fingertip\\
			\midrule
			\multicolumn{4}{l}{\textit{EEG (S4)}}\\
			Excitatory gain A, inhibitory gain B & all & strength of excitatory and inhibitory synaptic responses in the cortical column & their balance separates normal rhythm from seizure-like dynamics\\
			E/I ratio A/B & all & excitation--inhibition balance & epilepsy, anaesthesia depth, neurodevelopmental conditions\\
			Rate constants a, b & aperiodic, band power & how fast excitatory and inhibitory responses rise and decay & set the dominant rhythm (alpha) and its peak frequency\\
			Connectivity C & all & strength of coupling between populations & synchrony and changes associated with several disorders\\
			Input mean, variability & aperiodic & level and fluctuation of drive from other regions & arousal state and vigilance\\
			\botrule
		\end{tabularx}
	\end{table}

	\paragraph{Contributions}
	\begin{enumerate}
		\item A benchmark of 33 physiological targets across voice, ECG, PPG and EEG with known ground truth. It compares five quantum encoders with raw descriptors and with classical maps matched in dimension or readout size.
		\item Controlled experiments that isolate rotation range, qubit allocation and readout observables as sources of loss.
		\item Participant-disjoint clinical evaluations on four datasets with paired confidence intervals.
		\item Reporting guidance for encoder design, with released code, data and a preregistered protocol.
	\end{enumerate}

	\paragraph{Organisation of the paper}
	Section~\ref{sec:related} reviews related work. Section~\ref{sec:methods} describes the data, encoders and evaluation. Section~\ref{sec:results} answers RQ1--RQ3 in turn. Section~\ref{sec:discussion} summarises the answers and their practical implications, followed by limitations, future directions and conclusions. The appendices hold the signal models, full target-level tables and the commands that reproduce the main figures.

\section{Related work}\label{sec:related}
	\subsection{Quantum encoding and biosignal models}
	Amplitude encoding prepares a normalised state vector, while angle encoding maps input values to gate rotations. Index/value encoders condition a value rotation on a position register. Data re-uploading introduces further input-dependent rotations \cite{perezsalinas2020}. The encoding gates determine the frequencies accessible to a variational model, and the rest of the circuit controls the associated coefficients \cite{schuld2021}. In speech emotion recognition, Rajapakshe et al.\ combine a convolutional representation with quantum embeddings, while HQTN-SER combines a classical latent representation with measurements from a small tensor-network circuit \cite{rajapakshe2025,hqtn2026}. These examples motivate separating the effect of the input representation from that of the encoding. Our comparison uses fixed representative circuits and does not reproduce the published end-to-end classifiers.

	Benchmarking studies report that tuned classical baselines often match or exceed small quantum classifiers \cite{bowles_benchmark2024}, and related work assesses what the quantum layer contributes in hybrid networks \cite{freinberger_assessment2026}. Supervised quantum models with fixed encodings can be written as kernel methods \cite{schuld_kernel2021}. Whether a quantum kernel helps depends on the data \cite{huang_data2021}, and kernel values can concentrate as circuits grow \cite{thanasilp_concentration2024}. We therefore compare each encoder with classical maps of matched dimension or readout size.

	Other ECG studies compare hybrid quantum-classical networks \cite{bmc2026,ecgscaling2026}, quantum transforms \cite{dhara2025} and quantum-inspired kernels \cite{qadk2026}. Quantum-inspired feature fusion has been applied to EEG seizure detection \cite{jayanthi2026}, and audio studies have used time-series encodings and federated quantum learning \cite{qtse,qfsm}.
	
	Table~\ref{tab:lit} shows how selected speech, ECG, PPG and EEG studies prepare inputs for small circuits. The benchmark comparisons reflect similarities in the input mapping. Our experiments use representative encoders to measure physiological read-back.

	\subsection{Physiology-informed descriptors}
	In voice analysis, inverse filtering estimates properties of the glottal source \cite{alku1992,airaksinen2014}. Recurrence and scaling measures characterise nonlinear dynamics \cite{little2007}. Common ECG descriptors include intervals, wave amplitudes and heart-rate variability. PPG morphology can be described by crest time, reflection index and notch timing. EEG descriptors include band power, the aperiodic slope and complexity. We compare these physiological descriptors with conventional spectral summaries and waveform templates.

\section{Materials and methods}\label{sec:methods}
	\subsection{Overview}
	Figure~\ref{fig:design} shows the pipeline. We generate synthetic signals with known parameters, apply signal-specific degradations and extract physiological descriptors or conventional summaries. Each representation, raw or encoded, is passed to the same type of classical probe, and its predictions are scored against the known parameters on the same test items. The clinical analyses in Section~\ref{sec:realm} follow the same design with clinical labels in place of generator parameters.

	\subsection{Datasets and evaluation splits}\label{sec:datasets}
	Table~\ref{tab:datasets} lists the synthetic datasets, real voice corpora and clinical datasets. Synthetic development and test items have separate source identifiers and generator seeds. For real recordings, participants are kept disjoint between probe training and evaluation (Section~\ref{sec:realm}).

	\begin{table}[htbp]
		\caption{\textbf{Datasets and prediction tasks.} DEV/test denotes separate synthetic development and test datasets. Grouped splits keep participant identifiers disjoint between probe-training and evaluation groups. The clinical preprocessing is described in Section~\ref{sec:realm}. Counts refer to items, segments, records or epochs, with participants in parentheses where available.}\label{tab:datasets}
		\footnotesize\setlength{\tabcolsep}{3pt}
		\begin{tabularx}{\linewidth}{@{}p{1.65cm}p{2.1cm}lYcp{1.6cm}p{2.7cm}@{}}
			\toprule
			Category & Dataset & ID & Task & Type & Split & Samples (participants)\\
			\midrule
			\textbf{Synthetic} & Voice (LF source with tract and two-mass folds) \cite{fant1985,steinecke1995} & S1 & read back open quotient, speed quotient, return phase, F1, F3 & R & DEV/test & 3,000 + 1,500 dev, 1,500 + 750 test, $\times$6 conditions\\
			& ECG (ECGSYN) \cite{ecgsyn} & S2 & read back 11 rhythm, interval, amplitude-ratio and width parameters & R & DEV/test & 2,000 dev, 1,000 test, $\times$6\\
			& PPG (pulse-wave model) & S3 & read back 9 rhythm, timing, amplitude and respiratory parameters & R & DEV/test & 2,000 dev, 1,000 test, $\times$6\\
			& EEG (Jansen--Rit) \cite{jansenrit} & S4 & read back 8 neural-mass parameters & R & DEV/test & 2,000 dev, 1,000 test, $\times$6\\
			\midrule
			\textbf{Real voice} & CREMA-D \cite{cremad} & C1 & predict physiological descriptors from spectral summaries & R & 5-fold & 7,700 segments (91)\\
			& RAVDESS \cite{ravdess} & C2 & as C1 & R & 5-fold & 1,649 (24)\\
			& EmoDB \cite{emodb} & C3 & as C1 & R & 5-fold & 874 (10)\\
			& Saarbruecken Voice Database \cite{svd} & C4 & as C1 & R & 5-fold & 1,735 (1,416)\\
			\midrule
			\textbf{Clinical} & PVQD \cite{pvqd} & T1 & clinician-rated breathiness, roughness, severity (CAPE-V), grade (GRBAS) & R & 5-fold & 3,486 segments (292) at intake. 3,480 (290) in the breathiness analysis\\
			& PTB-XL \cite{ptbxl} & T2 & abnormal vs normal (cardiologist superclasses) & C & official & 6,000 train (5,651) / 4,213 test (3,725)\\
			& PTB-XL \cite{ptbxl} & T3 & age & R & official & as T2\\
			& Hb-PPG \cite{hbppg} & T4 & age & R & 5-fold & 252 (252)\\
			& Hb-PPG \cite{hbppg} & T5 & diastolic blood pressure & R & 5-fold & 241 (241)\\
			& Sleep-EDF expanded \cite{sleepedf} & T6 & sleep stage W / N1 / N2 / N3 / REM & M & 5-fold & 13,934 epochs (51)\\
			\botrule
		\end{tabularx}
	\end{table}

	\subsection{Evaluation chronology and provenance}\label{sec:prereg}
The voice study was preregistered on OSF (\url{https://osf.io/m7tkg/}) on 12 October 2026. A multimodal update dated 30 October 2026 documented predictions M1–M6 and stated that the sealed test sets had not been opened. Local manifests also date the first multimodal test runs to 30 October 2026. Their within-day ordering has not been independently established, so M1–M6 are reported as documented predictions. The subsequent bottleneck, rotation-range, allocation, readout, probe and seed analyses were exploratory. The allocation comparison was repeated on a separately generated voice set that had also been examined in earlier follow-up analyses. Second, separately generated test sets also provide the parenthesised scores in Table~\ref{tab:bottleneck} and the thin curves in Figure~\ref{fig:sweep}.

Two evaluation protocols are reported. The original benchmark in Table~\ref{tab:heat_synth} uses full-range rotations and a narrower kernel-ridge grid. The outcomes in Table~\ref{tab:registered} come from the original prediction-specific evaluations. The follow-up controls in Tables~\ref{tab:bottleneck}, \ref{tab:angle-ablation} and~\ref{tab:benchmark-allocation} and Table~\ref{tab:capacity-targets} use the wider grid in Section~\ref{sec:enc} and report the product encoder at half range unless full range is stated. Where the two protocols give different values for the same encoder, the difference reflects these settings.

\subsection{Synthetic signal generation}\label{sec:gen}
	Each synthetic signal comes from a physiological forward model with known input parameters. Voice uses the Liljencrants--Fant glottal model with a resonator vocal tract, and a two-mass vocal-fold model for irregular voice \cite{fant1985,steinecke1995}. ECG uses ECGSYN \cite{ecgsyn}. PPG uses a pulse model with a systolic and a reflected diastolic wave. EEG uses the Jansen--Rit neural-mass model \cite{jansenrit}. Parameters are drawn by Latin-hypercube sampling and kept as prediction targets. Held-out sets use different seeds and source identifiers. Five signal-specific degradations, including noise, reverberation, powerline interference, baseline wander, motion and eye-blink artefacts, are applied to each clean item. ~\ref{app:generators} gives the model equations and settings.

	\subsection{Physiological registers and their validation}\label{sec:reg}
	Voice uses 33 descriptors grouped into glottal source, vocal tract, perturbation and nonlinear dynamics. The glottal group uses quasi-closed-phase inverse filtering \cite{airaksinen2014} and includes NAQ, QOQ, OQ, SQ, source H1--H2, HRF and spectral tilt. Tract features include Praat formants F1--F4, bandwidths and four log-area principal components. Perturbation measures include jitter, shimmer, HNR and CPPS. Nonlinear descriptors include RPDE, DFA, PPE, sample entropy, split-half Lyapunov exponent and recurrence quantification measures \cite{little2007,nolds}.
	
	ECG uses 25 descriptors covering rhythm, heart-rate variability, intervals, amplitude ratios and complexity. PPG uses 22 descriptors covering rhythm, pulse morphology, respiratory modulation and complexity. EEG uses 24 descriptors covering spectral power and shape, Hjorth parameters, higher moments and complexity. Conventional inputs include MFCC means and standard deviations and log-mel means for voice, 20 Welch band-power values, and 64-sample representations of the ECG beat, PPG pulse and EEG epoch. A target is retained when its raw-descriptor development-set $R^2$ reaches 0.30. PPG diastolic delay and notch depth were excluded with scores of 0.10 and 0.04. ECG LF/HF and EEG gains A and B were retained and flagged as weak targets.
	
	\subsection{Real recordings}\label{sec:realm}
	We used existing recordings from CREMA-D \cite{cremad}, RAVDESS \cite{ravdess}, EmoDB \cite{emodb}, PVQD \cite{pvqd}, the Saarbruecken Voice Database \cite{svd}, PTB-XL \cite{ptbxl}, Hb-PPG \cite{hbppg} and Sleep-EDF Expanded \cite{sleepedf}. PVQD ratings were averaged over raters. The extracted cohort contained 3,486 segments from 292 participants. The breathiness analysis used 3,480 segments from 290 participants. PTB-XL used lead II resampled from 500 to 250 Hz, official patient-disjoint folds 1--8 for training and 9--10 for testing, and a 6,000-record training subsample. The label contrasted NORM-only records with records assigned any abnormal superclass. The PPG analysis used the 940 nm fingertip channel and included 252 participants for age. The EEG analysis used night-one Fpz--Cz 30-second epochs from 51 participants, with up to 60 epochs per stage per participant. No participants were recruited for this work.
	
	For PVQD, Hb-PPG and Sleep-EDF, we used five outer folds grouped by participant. Learned representation transformations, including scaling, the log-area PCA, the angle-PCA projection and encoder-output standardisation, were fitted on the outer training data and applied to the held-out participants. PVQD descriptors followed the same register order as the synthetic voice descriptors. PTB-XL used official folds 1--8 for training and folds 9--10 for evaluation, with preprocessing fitted on the training data. Kernel-ridge hyperparameters were selected using participant-grouped cross-validation on the representations fitted within each outer training set.
	
	\subsection{Encoders, controls and probes}\label{sec:enc}\label{sec:stats}
	For synthetic encoding, we use the training data to estimate the 0.5th and 99.5th percentiles and the standardisation parameters. We clip standardised angle inputs at $\pm3$. This design choice affects about 0.3\% of values for a Gaussian variable and stops rare outliers from setting the rotation range. Full range maps the clipped inputs to rotation angles in $[-\pi,\pi]$, and half range maps them to $[-\pi/2,\pi/2]$. The nominal budget sets the width of the product, register-local CZ and angle-PCA encoders.

	\begin{itemize}
		\item \textbf{Amplitude encoding} loads an $\ell_2$-normalised vector into $\lceil\log_2 d\rceil$ qubits for $d$ descriptors.
		\item \textbf{Angle-PCA} loads the leading principal components as $R_Y$ rotations followed by a CZ chain.
		\item \textbf{Index/value encoding} uses a uniform superposition of indices and a controlled $R_Y$ rotation for a four-bit quantised value. For the physiological inputs this uses six or seven active qubits.
		\item \textbf{Product encoding} places physiological registers on disjoint qubits and applies up to three descriptor rotations per qubit using $R_X$, $R_Y$ and $R_Z$.
		\item \textbf{Register-local CZ} adds a CZ chain within each product-encoder register.
	\end{itemize}
	Figure~\ref{fig:encoders} draws each encoder and control as a dimension flow: the classical step before the circuit, the circuit, the number of dimensions a one- and two-body Pauli measurement can see, and the size of the readout vector.
	\input{fig_encoders}

	We measure $\langle X\rangle$, $\langle Y\rangle$ and $\langle Z\rangle$ on each qubit and $\langle ZZ\rangle$ on all pairs. The readout-matched classical control maps the input directly to the product readout size using a Gaussian projection and a hyperbolic tangent. At nominal $Q=12$, the bottleneck control projects the input to $2Q=24$ features, applies a hyperbolic tangent and uses a second random projection and nonlinearity to produce 102 features. This matches both the product-state dimension bound and the output feature count. For simulated noise, we apply a uniformly random Pauli with probability $p$ after each recorded operation. We average sixteen trajectories and divide 4,096 shots across them. Some recorded amplitude and index/value operations are composite, so the noise model operates at the recorded-operation level.

	The probes use ridge regression and RBF kernel ridge. Synthetic hyperparameters are selected by three-fold cross-validation on training rows. Equation~\eqref{eq:paired-r2} defines the score change on the same test items.
	\begin{equation}\label{eq:paired-r2}
		\Delta R^2 = R^2_{\mathrm{encoded}} - R^2_{\mathrm{raw}}.
	\end{equation}
	We use Eq.~\eqref{eq:paired-r2} to compare synthetic recovery and estimate 95\% intervals with 1,000 paired item-bootstrap resamples. Here, loss means lower measured recoverability from the selected features under the stated probe and training conditions. Relative percentages divide the score change by the positive $R^2$ of the reference condition. The reference is the raw-descriptor score unless stated otherwise. Within-encoder contrasts use equal allocation or the no-CZ circuit as the reference. The intervals are pointwise. Clinical results use absolute changes in $R^2$ or AUROC with paired participant-bootstrap intervals. Predictions from five outer folds are pooled before resampling. PTB-XL uses predictions on its official test folds. Multiclass evaluation uses one-versus-rest macro-AUROC.

\paragraph{Allocation and readout experiments}
These experiments were designed for this study. The encoding determines which functions of the input a model can access \cite{schuld2021}, so each experiment changes one encoding choice while holding the data, probe and readout size fixed. The allocation experiment uses the benchmark product encoder with half-range rotations and two layers. The default feature-to-qubit order was retained, with either $(3,3,3,3)$ or $(2,5,2,3)$ qubits across source, tract, perturbation and nonlinear registers. Both conditions use the same 3,000 development items, training-fitted representation, 102 observables and probe procedure. Each voice test set contains 1,500 items. Explicit equal allocation was checked against the original benchmark entry point.

For the angle-PCA ablation, PCA is fitted once on development descriptors. We compare its twelve components directly, their sine--cosine features, and circuits using the same angles $\pi\,\mathrm{clip}(z,-3,3)/3$. Circuit conditions vary CZ gates and observables while holding projected inputs fixed. Standard readout uses single-qubit $X,Y,Z$ and pairwise $ZZ$ expectations. The compensated condition replaces each observable $P$ by $UPU^\dagger$, where $U$ is the CZ chain. Some resulting strings act on three qubits. This retains 102 features and reproduces analytic no-CZ expectations with different measurement requirements.

The follow-up controls use RBF kernel ridge with three-fold development cross-validation over a wider grid. The grid uses $\alpha\in\{10^{-4},10^{-3},10^{-2},0.1,1,10\}$ and $\gamma\in\{0.003,0.01,0.03,0.1,0.3,1,3,10\}/d$ for feature width $d$. Output standardisation is fitted on development rows. Means consistently use five voice, eleven ECG, nine PPG and eight EEG targets. Excluded PPG targets remain supplementary.

\paragraph{Robustness checks}
The earlier rotation-range sweep uses a separate implementation. Its within-implementation comparisons vary rotation scale, clipping and smooth compression. Classical controls include PCA-only projections and fixed nonlinear expansions. To test whether conclusions depend on the kernel probe, we refitted the product-encoder comparison with histogram gradient boosting, a tree ensemble that bins each feature and needs no kernel width \cite{ke2017lightgbm,pedregosa2011}. It uses 400 iterations, learning rate 0.05 and maximum depth 6. Learning curves vary probe-training size while retaining the development-fitted representation. Training-subset and generator-seed controls assess sensitivity to development data.

\subsection{Properties of the encoding and readout}\label{sec:props}
	The four properties below are standard results of quantum information theory \cite{nielsen2010}, restated for the circuits used here. They explain where an encoding can lose information and motivate the controlled experiments in Section~\ref{sec:rq2}. Let $r_q\in S^2$ be the Bloch vector of qubit $q$ and let $m$ be the measurement vector.
	
	\paragraph{Proposition 1. Product-state dimension}
	Each qubit in a pure product state is described by two angles on the Bloch sphere \cite{nielsen2010,schuld2021}, so a product circuit cannot represent more than two input dimensions per qubit. Formally, Pauli-string expectations factorise in a product circuit, so $m=\Phi(r_1,\dots,r_n)$ for a fixed polynomial $\Phi$. The image has dimension at most $2n$. At regular points, a register with $d_R>2n_R$ has fibre dimension at least $d_R-2n_R$. This bound gives a necessary dimensional condition for recovering arbitrary inputs under the tested construction. Recovery also depends on which registers carry the relevant information.
	
	\paragraph{Proposition 2. Fixed entanglers}
	A fixed gate can be moved from the state to the measured observable without changing any expectation value (the Heisenberg picture \cite{nielsen2010}). For a data-independent unitary $U$ and an observable $P_j$,
	\begin{equation}\label{eq:fixed-entangler}
		\operatorname{Tr}(U\rho U^\dagger P_j)=\operatorname{Tr}(\rho U^\dagger P_j U).
	\end{equation}
	Equation~\eqref{eq:fixed-entangler} expresses the transformed readout as a fixed polynomial of the product-state Bloch vectors. The unitary can change which functions are available to a probe through the selected measurements.
	
	\paragraph{Proposition 3. Depolarising rescaling}
	Depolarising noise shrinks every Bloch vector by the same factor \cite{nielsen2010}. A single-qubit depolarising map in the noise convention used here acts as
	\begin{equation}\label{eq:depolarising}
		\mathcal D_p(x,y,z)=\left(1-\frac{4p}{3}\right)(x,y,z).
	\end{equation}
	Equation~\eqref{eq:depolarising} commutes with single-qubit unitaries. Standardisation removes exact, nonzero constant rescaling of a product-state readout. Finite-shot and trajectory fluctuations remain. In circuits that interleave noise, two-qubit gates and data-dependent rotations, the effect can depend on the input.
	
	\paragraph{Proposition 4. Angular aliasing}
	Rotation angles are periodic, so two different inputs can produce the same state \cite{nielsen2010}. For $R_Y(b)R_X(a)\lvert0\rangle$, the angle pairs $(a,b)$ and $(\pi-a,b+\pi)$ represent the same physical state. The two-angle map is injective for $|a|<\pi/2$ with $b$ interpreted modulo $2\pi$.
	
	\section{Results}\label{sec:results}
	Results follow the three research questions. Unless stated otherwise, synthetic results use the clean held-out set, the kernel-ridge probe and the nominal 12-qubit budget. Changes are reported relative to raw descriptors using Eq.~\eqref{eq:paired-r2}, and ``kept'' means the encoded $R^2$ as a percentage of the raw-descriptor $R^2$. ~\ref{app:results} gives every target-level table.

	\subsection{RQ1: How much physiological information does each encoder keep?}\label{sec:rq1}
	\noindent\fbox{\parbox{\dimexpr\linewidth-2\fboxsep-2\fboxrule}{\textbf{Finding 1.} Physiological descriptors recover glottal and rhythm parameters better than conventional spectral summaries. After encoding at full range, a readout-matched classical map kept at least 97\% of raw recovery, the product encoder kept 60--94\% and angle-PCA kept 32--74\%. With half-range rotations the product encoder kept 85--100\%.}}

\begin{figure}[!htb]\centering\includegraphics[width=\linewidth]{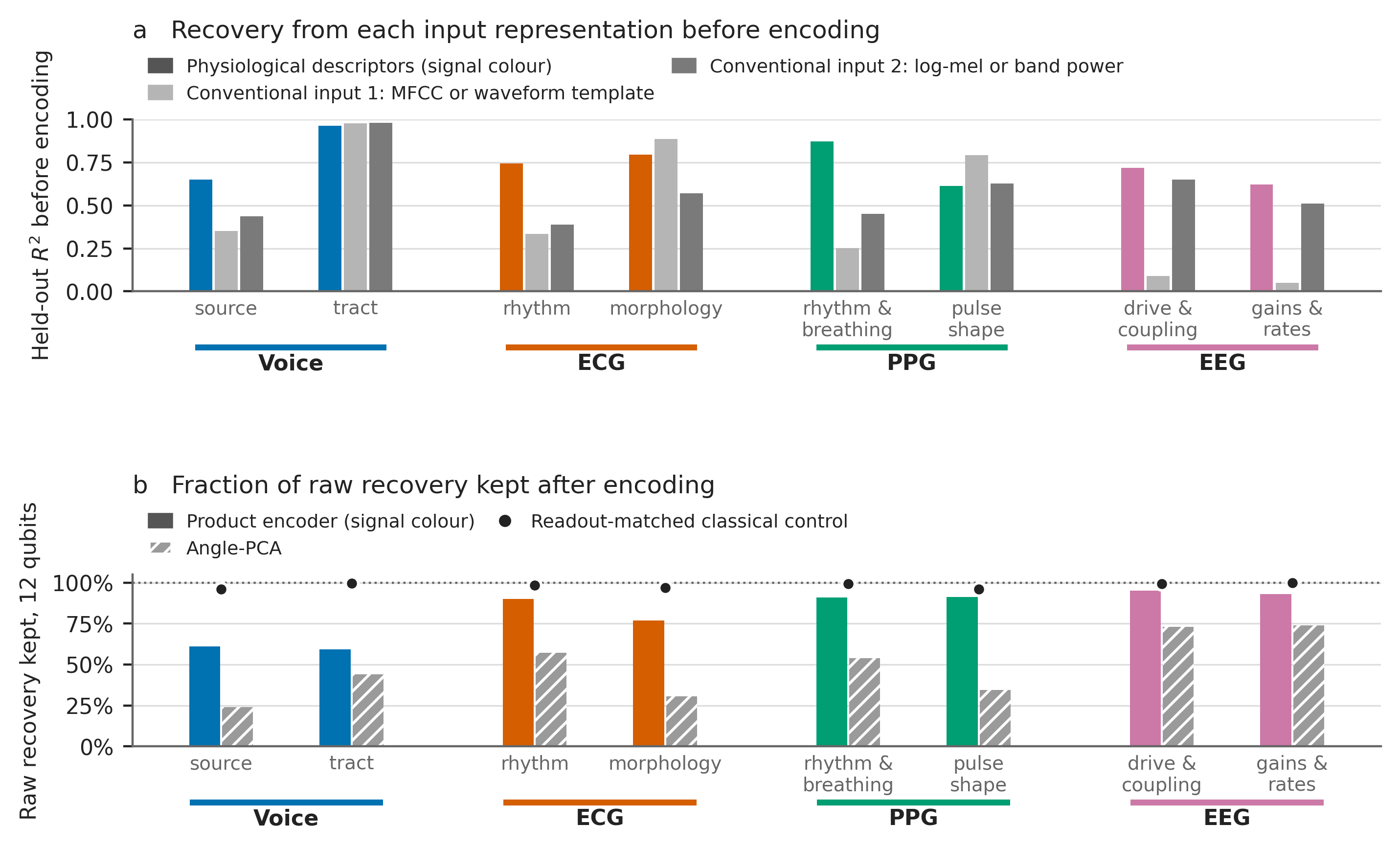}
		\caption{\textbf{Recovery before and after encoding.} (a) Held-out read-back $R^2$ for physiological descriptors and two conventional inputs before encoding, averaged over the targets in each group. (b) Fraction of raw $R^2$ kept by the product encoder and angle-PCA at the nominal 12-qubit budget (full range). Black dots mark the readout-matched classical control. The dotted line marks 100\%.}\label{fig:filters}
	\end{figure}

	\paragraph{The input representation sets the ceiling}
	The input representation influences recovery before encoding (Figure~\ref{fig:filters}a). In voice, MFCC statistics and log-mel means recover open quotient at $R^2$ of 0.31 and 0.49, compared with 0.76 for physiological descriptors. Both spectral summaries recover formants well ($R^2$ of 0.97--0.99). On CREMA-D and the Saarbruecken Voice Database, spectral summaries predict vocal-tract descriptors at median speaker-disjoint $R^2$ of 0.40--0.60 and glottal descriptors at $-0.02$ to 0.29. Median beats and pulses recover ECG amplitude ratios and widths ($R^2$ 0.82--0.99) and PPG crest and notch timing (0.71--0.83) well, but recover rhythm poorly ($R^2\le0.04$ for ECG heart-rate variability, ECG LF/HF and PPG respiratory rate). Physiological descriptors were therefore not better for every morphology target, and the documented prediction M5 did not hold for ECG and PPG morphology.

\begin{figure}[!htb]\centering\includegraphics[width=.82\linewidth]{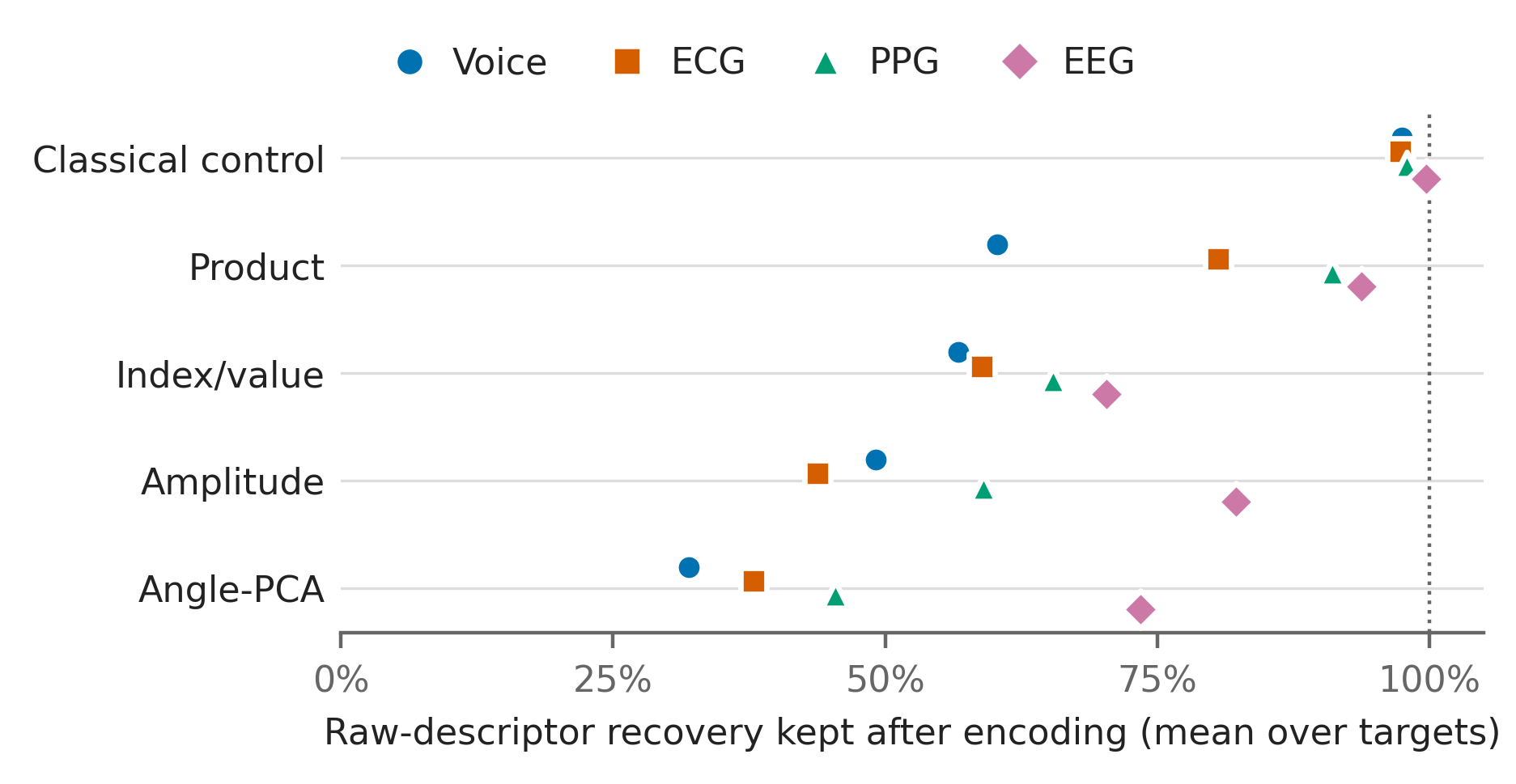}
		\caption{\textbf{How much raw-descriptor recovery each encoder keeps.} Mean over benchmark targets of encoded $R^2$ divided by raw $R^2$ (5 voice, 11 ECG, 9 PPG and 8 EEG targets) at the nominal 12-qubit budget with full-range rotations. The dotted line marks 100\%. Target-level values with 95\% intervals are in Table~\ref{tab:heat_synth}.}\label{fig:overview}
	\end{figure}

	\paragraph{Encoders differ widely}
	Figure~\ref{fig:overview} summarises the original benchmark at full range. The readout-matched classical control kept 97--100\% of raw recovery in every signal. The product encoder kept 60\% in voice, 81\% in ECG, 91\% in PPG and 94\% in EEG. Index/value and amplitude encoding kept 44--82\%, and angle-PCA kept the least in voice, ECG and PPG. Every quantum encoder lowered recovery of every voice parameter, with intervals excluding zero in all 25 cells. The product encoder lost least on the glottal source ($\Delta R^2=-0.07$ for open quotient) and most on the third formant ($-0.47$). Amplitude and index/value encoding showed the opposite pattern. Angle-PCA removed nearly all recovery of some targets, for example ECG S/R amplitude (0.85 to 0.03), voice return phase (0.46 to 0.04) and PPG crest time (0.53 to 0.07). Register-local CZ matched the product encoder to two decimals in ECG, PPG and EEG and differed by at most 0.03 in voice. Table~\ref{tab:heat_synth} lists all 33 targets with intervals.

	\paragraph{Comparison with a classical map of the same size}
	A fairer comparison holds the dimension fixed. Table~\ref{tab:bottleneck} uses the follow-up protocol (Section~\ref{sec:prereg}). Linear PCA-24, which matches the dimension available to a 12-qubit product state, lost at most 6\% of raw recovery. With half-range rotations the product encoder kept 85\% in voice and at least 95\% in ECG, PPG and EEG. It matched PCA-24 in PPG, exceeded it in EEG and fell below it in voice and ECG. Angle-PCA kept 33--80\%.

\input{tables/mechanism_summary}

\begin{figure}[htbp]\centering\includegraphics[width=\linewidth,height=.69\textheight,keepaspectratio]{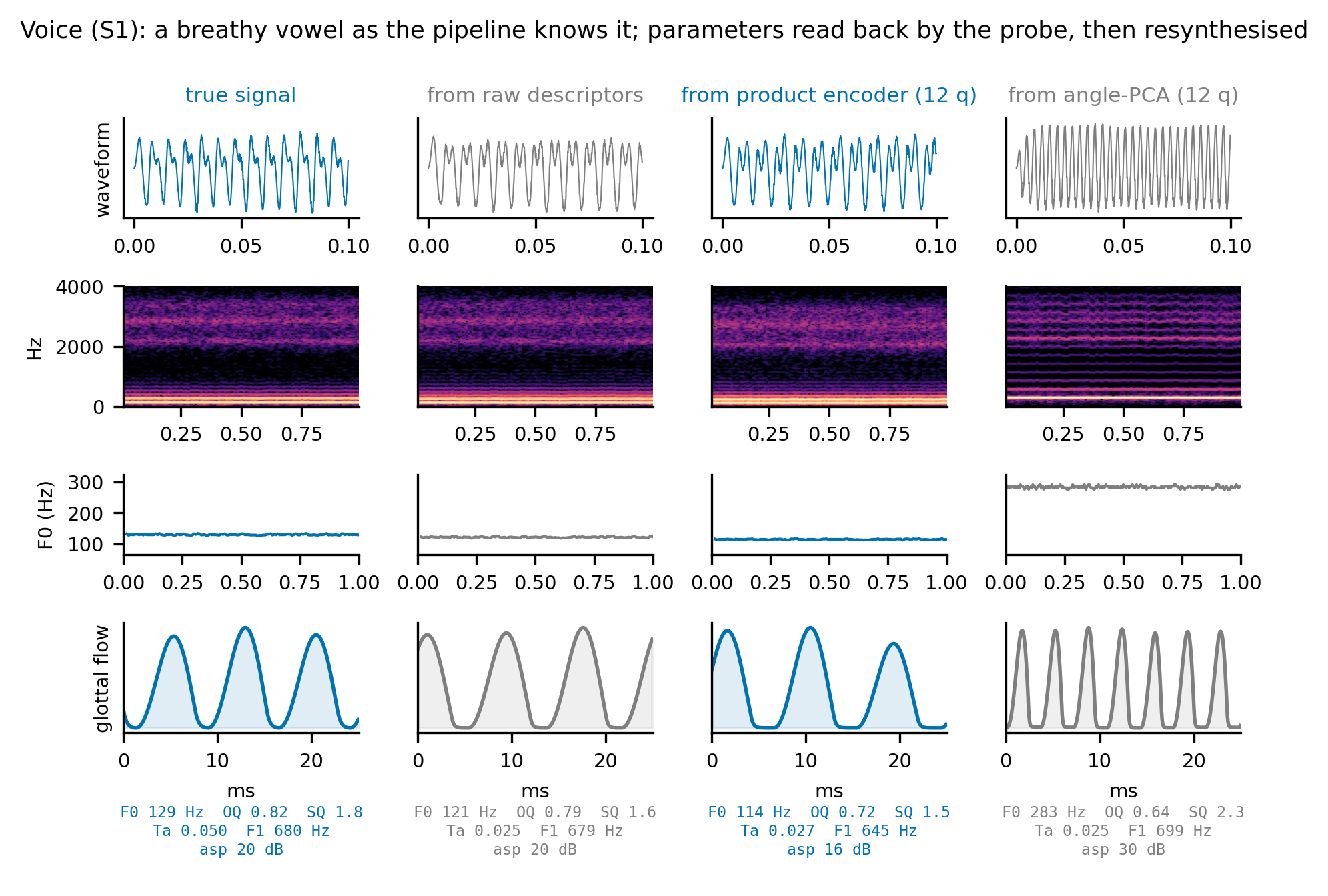}
		\caption{\textbf{Resynthesis of an illustrative voice sample.} The four columns show the generator output and waveforms resynthesised from kernel-ridge predictions based on raw descriptors, product-encoder measurements and angle-PCA measurements. The generator seed is held fixed. The selected example illustrates the consequences of decoding error for the waveform and does not summarise the test-set distribution.}\label{fig:recon}
	\end{figure}

	\paragraph{What the loss looks like}
	Figure~\ref{fig:recon} resynthesises a voice signal from decoded parameters using the original generator seed. For this example the true open quotient is 0.82 and the fundamental frequency is 129 Hz. The raw and product probes estimate the open quotient at 0.79 and 0.72, with pitch close to the original. The angle-PCA probe estimates 0.64 and 283 Hz. Figures~\ref{app:recon_ecg}--\ref{app:recon_eeg} show ECG, PPG and EEG examples.

   \subsection{RQ2: How do encoding design choices affect physiological parameter recovery?}\label{sec:rq2}
	\noindent\fbox{\parbox{\dimexpr\linewidth-2\fboxsep-2\fboxrule}{\textbf{Finding 2.} Rotation range, qubit allocation and measurement choice affected how accurately physiological parameters could be recovered after encoding. Halving the rotation range improved mean recovery in all four signals. Giving more qubits to the vocal-tract register improved formant recovery but reduced recovery of glottal parameters. In the angle-PCA control, adding CZ gates reduced recovery with the standard measurements. Adjusting the measured observables restored the no-CZ scores.}}

\begin{figure}[!htbp]\centering
\includegraphics[width=\linewidth]{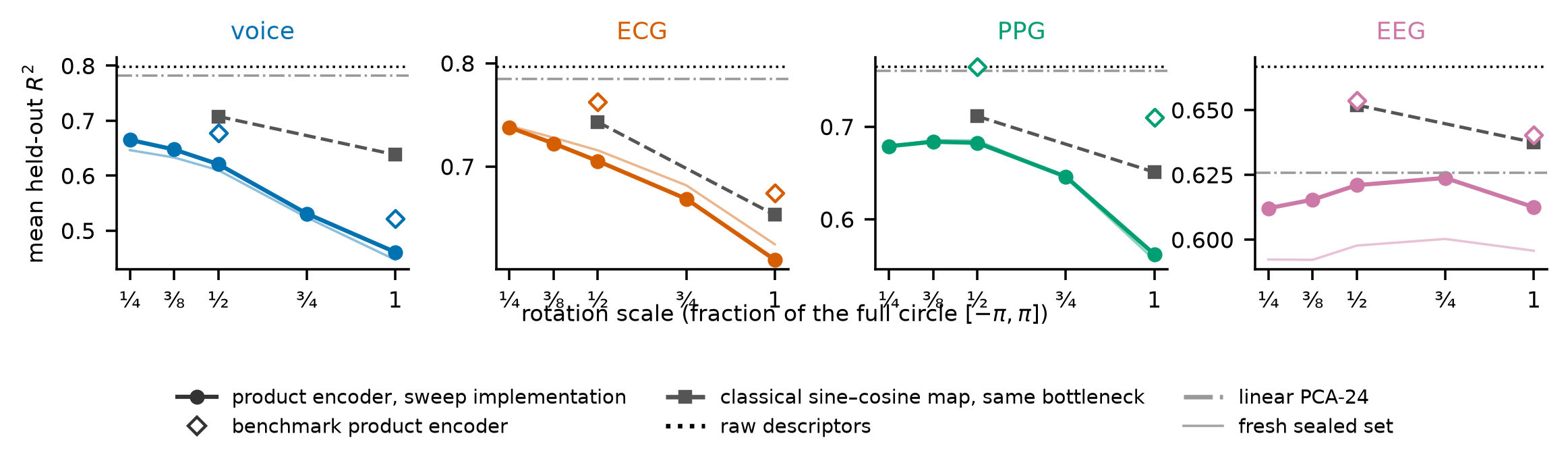}
\caption{\textbf{Recovery across rotation scales.} Solid curves show the sweep implementation and diamonds the benchmark encoder at full and half range. Dashed curves show the classical sine--cosine map. Horizontal references show raw descriptors and linear PCA-24. Thin curves show results on the second test sets. Means use the benchmark targets, including nine PPG targets.}\label{fig:sweep}
\end{figure}

	\paragraph{Rotation range}\label{sec:fold}
	Rotation angles are periodic. When inputs span the full range, two rotations on the same qubit can produce one state from two different input pairs (Proposition~4), so extreme values become hard to separate. Halving the range raised mean recovery by $+0.160$, $+0.096$, $+0.120$ and $+0.009$ in voice, ECG, PPG and EEG (Figure~\ref{fig:sweep}). The classical sine--cosine map gained $+0.070$, $+0.090$, $+0.060$ and $+0.014$, so a narrower range helped both periodic maps. Clipping and smooth compression improved selected scores. Table~\ref{tab:sweep} and Table~\ref{tab:folding-targets} give the values.

\begin{figure}[!htbp]\centering
\includegraphics[width=\linewidth]{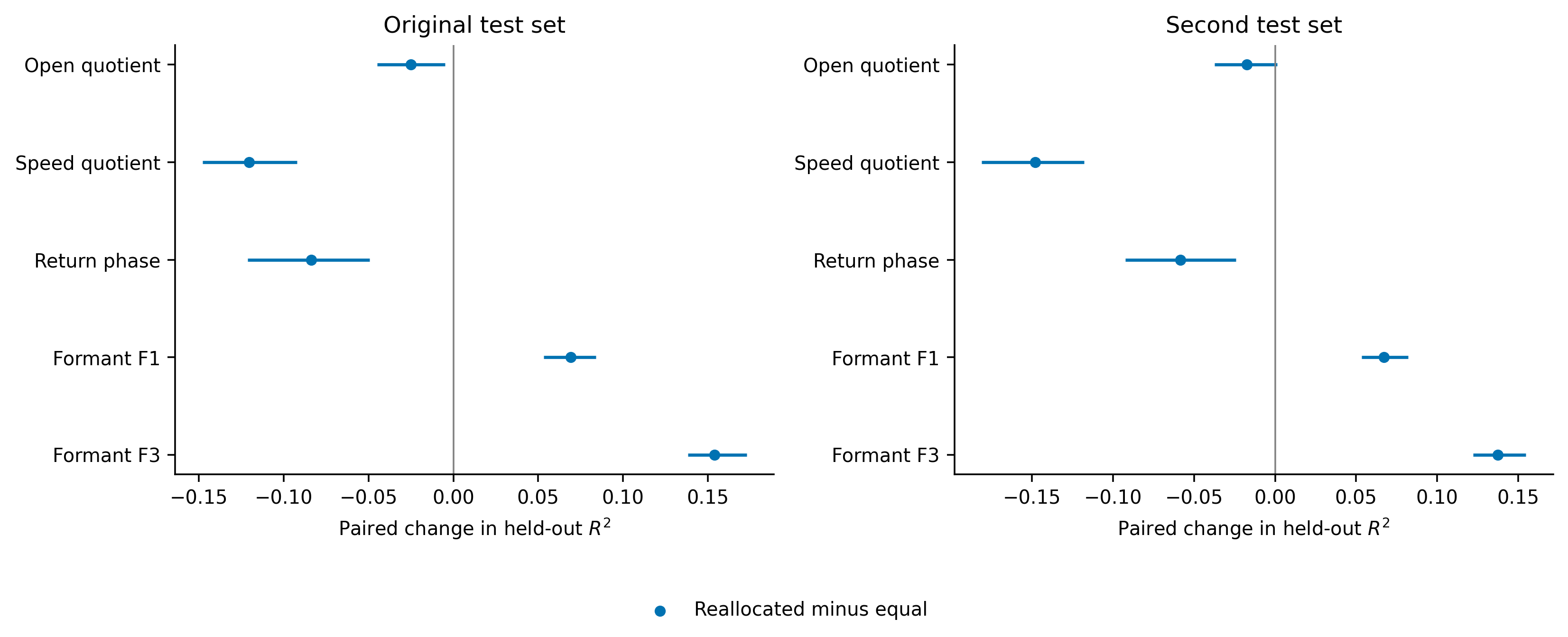}
\caption{\textbf{Benchmark voice reallocation on two test sets.} The separately generated second set had been examined in earlier follow-up analyses (Section~\ref{sec:prereg}). Changes compare $(2,5,2,3)$ with $(3,3,3,3)$ qubits at the same budget and rotation range. F1 and F3 improve while speed quotient and return phase decline on both sets. Intervals are pointwise 95\% paired item-bootstrap intervals.}\label{fig:benchmark-allocation}
\end{figure}

	\paragraph{Allocation of a fixed qubit budget}
	Moving from $(3,3,3,3)$ to $(2,5,2,3)$ qubits gives the vocal-tract register two more qubits, while the source and perturbation registers each lose one. F1 improved by 0.069 and F3 by 0.154 on the original test set, and by 0.067 and 0.138 on the second test set (Figure~\ref{fig:benchmark-allocation}). Speed quotient and return phase declined on both sets. Open quotient also declined, although its interval on the second test set includes zero. Mean recovery changed little, from 0.678 to 0.676 and from 0.669 to 0.665. Allocation therefore changes which targets are recovered while the average stays flat. Table~\ref{tab:benchmark-allocation} gives the absolute scores.

	The total budget also matters. At four qubits, all ECG and PPG targets and five of eight EEG targets lost more than 0.15 (Table~\ref{tab:budget} and Figure~\ref{app:curves}).

\begin{figure}[!htbp]\centering
\includegraphics[width=\linewidth]{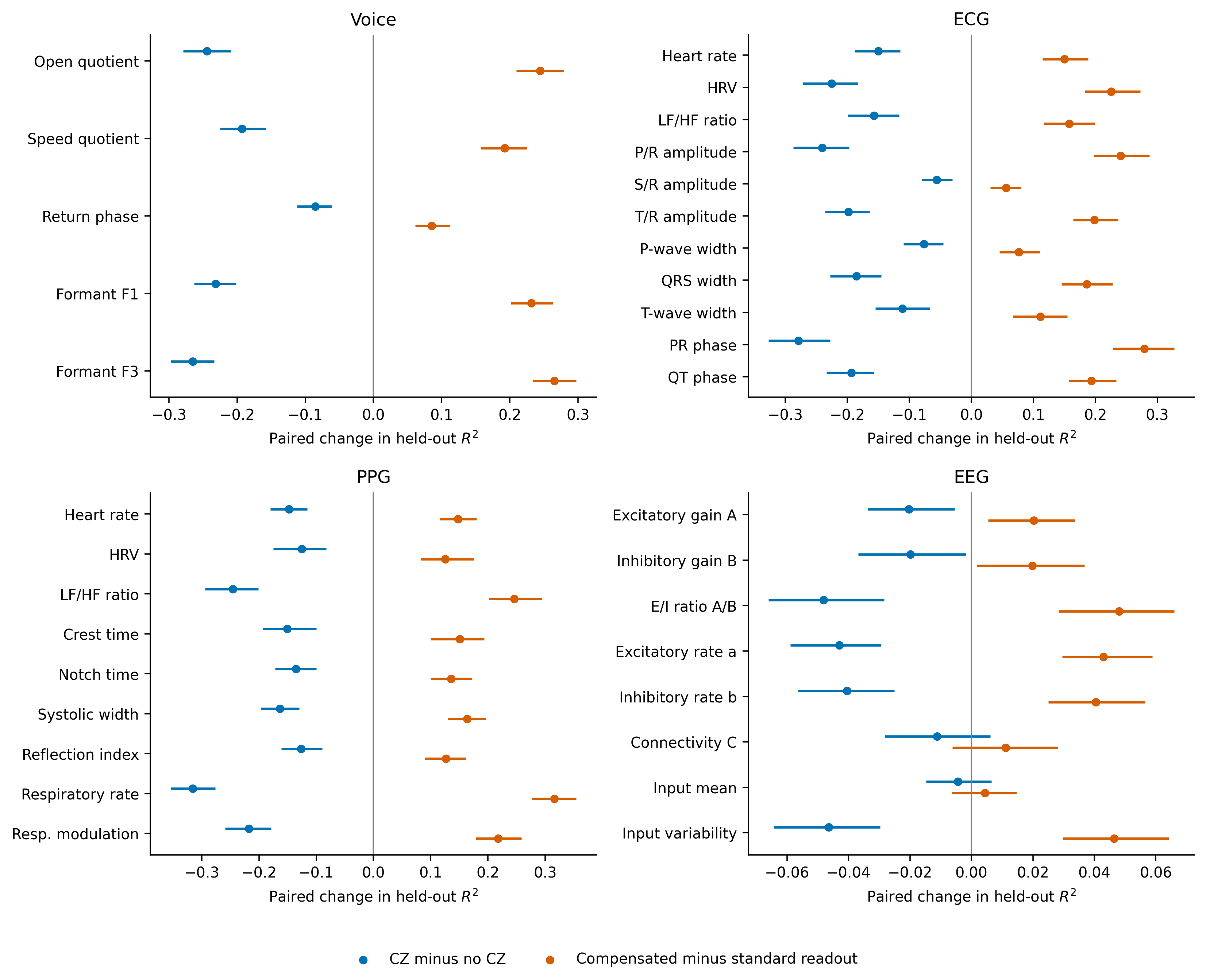}
\caption{\textbf{Paired effects of CZ and readout choice.} Blue points compare CZ with no CZ under the standard readout. Orange points compare compensated with standard readout after CZ. Intervals are pointwise 95\% paired item-bootstrap intervals. Compensation reproduces no-CZ features, so the contrasts are equal in magnitude with opposite signs.}\label{fig:angle-ablation}
\end{figure}

	\paragraph{Entangling gates and the measured observables}
	A CZ gate does not remove information. It moves part of it into correlations between three or more qubits, which single-qubit and pairwise measurements do not see (Proposition~2). Table~\ref{tab:angle-ablation} holds the PCA inputs and scaling fixed. Adding CZ while keeping the standard observables reduced mean recovery by 0.204 in voice, 0.170 in ECG, 0.181 in PPG and 0.029 in EEG. Paired intervals excluded zero for all voice, ECG and PPG targets and for six of eight EEG targets (Figure~\ref{fig:angle-ablation}). Measuring observables adjusted for the same CZ chain restored the no-CZ scores to numerical precision, as Eq.~\eqref{eq:fixed-entangler} predicts. The loss therefore came from the choice of observables. All circuit conditions stayed below the PCA-only baseline.

\input{tables/angle_ablation}

	\subsection{RQ3: Do these losses matter for clinical prediction?}\label{sec:rq3}
	\noindent\fbox{\parbox{\dimexpr\linewidth-2\fboxsep-2\fboxrule}{\textbf{Finding 3.} Half-range product encoding lowered voice breathiness and PPG age $R^2$ by about 11\% and changed ECG and sleep-stage AUROC by less than 0.01. Angle-PCA lowered breathiness and age $R^2$ by 79\% and 85\%. On these two regression tasks the readout-matched classical map lost less than either quantum encoder.}}

\begin{figure}[!htbp]\centering
\includegraphics[width=\linewidth]{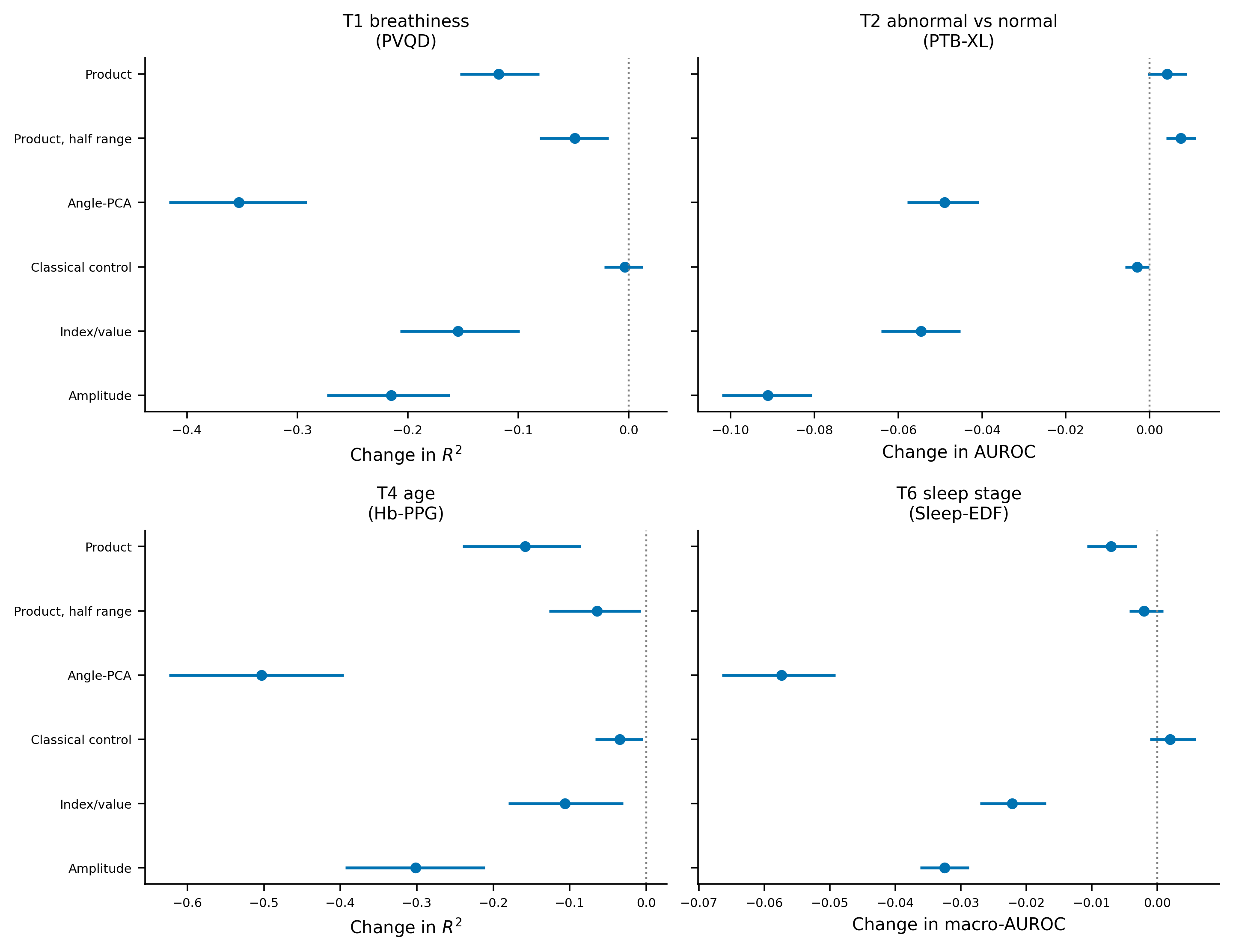}
\caption{\textbf{Clinical prediction changes.} Points and 95\% paired participant-bootstrap intervals compare each representation with raw physiological descriptors. Panels use task-specific scores and horizontal scales.}\label{fig:clinical-paired}
\end{figure}

	\medskip
	Figure~\ref{fig:clinical-paired} compares each representation with raw descriptors on the four clinical tasks. For breathiness, full-range product encoding changed $R^2$ by $-0.118$ (95\% paired interval $[-0.153,-0.081]$) and half range by $-0.049$ ($[-0.080,-0.018]$). For PPG age the changes were $-0.158$ ($[-0.240,-0.085]$) and $-0.064$ ($[-0.127,-0.007]$). For ECG abnormality, AUROC changed by $+0.004$ at full range and $+0.008$ at half range, and sleep-stage macro-AUROC changed by $-0.007$ and $-0.002$. Angle-PCA changed breathiness $R^2$ by $-0.353$, PPG age $R^2$ by $-0.503$, ECG AUROC by $-0.049$ and sleep-stage macro-AUROC by $-0.057$. The readout-matched classical map changed breathiness $R^2$ by $-0.004$ and PPG age $R^2$ by $-0.035$. Table~\ref{tab:clin_paired} gives every interval and Table~\ref{tab:clin} the remaining inputs.

	\subsection{Robustness checks and documented predictions}\label{sec:probes}
	\paragraph{Probe and training data}
	Replacing kernel ridge with histogram gradient boosting changed mean product-encoder $R^2$ by $+0.029$, $+0.040$, $+0.083$ and $-0.019$ in voice, ECG, PPG and EEG. Learning curves were still rising at the largest tested size of 2,400 voice items and 1,200 items for the other signals (Table~\ref{tab:probe-size}). Across training subsets, target-level standard deviations were below 0.007. Across generator seeds they were below 0.025 for the product encoder and 0.052 for angle-PCA (Table~\ref{tab:seed-sensitivity}).

	\paragraph{Simulated noise and degraded signals}
	We predicted that depolarising noise at $p=0.01$ would cost the product encoder more than 0.10 (E8). It cost 0.02 in voice and under 0.05 in the other signals, while index/value encoding fell to $R^2\approx0$ (Figure~\ref{app:noise}). Eq.~\eqref{eq:depolarising} explains why: the exact channel shrinks each single-qubit readout by a constant that standardisation removes, leaving only finite-shot fluctuation. Reverberation reduced glottal recovery before any encoding. Raw-descriptor open-quotient recovery fell from 0.76 to 0.17 at RT60 0.3~s while F1 stayed at 0.88, and no representation transferred a clean-fitted probe to degraded audio (Figure~\ref{app:transfer}).

	\paragraph{Documented predictions}
	Two documented predictions were not supported (E8 and M5), and several held only for some targets. Table~\ref{tab:registered} lists every prediction with its outcome.

\section{Discussion}\label{sec:discussion}
Table~\ref{tab:lit} places the present study alongside selected quantum biosignal models. These studies evaluate task performance using different input representations and quantum circuits. Our study examines a complementary question by measuring how accurately named physiological parameters can be recovered from the selected circuit measurements.

\input{tables/literature}
The comparison concerns differences in evaluation focus rather than a ranking of published models. We tested representative encoders rather than reproducing each end-to-end system. The allocation and readout controls add evidence that the same nominal qubit budget can support different levels of recovery for different physiological parameters.

Classical baselines set the reference for these comparisons. Linear PCA-24 has the same dimension as the 12-qubit product state and lost at most 6\% of raw recovery. These comparisons show that reducing the input dimension alone did not account for all observed differences in recovery. The tested nonlinear maps and quantum encoding pipelines produced different scores under the stated probe and training conditions.
This agrees with benchmarking work in which tuned classical baselines often match or exceed small quantum classifiers \cite{bowles_benchmark2024}.

Table~\ref{tab:angle-ablation} compares successive stages of the tested angle-PCA pipeline, from PCA projection to angle mapping and circuit measurement. Projection to twelve components lowers mean recovery by 8--18\% relative to raw descriptors. Full-range angles are periodic, so inputs near $+3$ and $-3$ standard deviations map to neighbouring states, and the sine--cosine features of the fixed angles lose further recovery. In the fixed-input circuit comparison, adding the CZ chain reduced recovery from the standard observables. Observables adjusted for the same CZ chain restored the no-CZ scores, showing that this reduction depended on how the circuit was measured. The adjusted observables keep the feature count but require different measurements. Several published designs combine projection, angle encoding and entangling layers (Table~\ref{tab:lit}), so the measured observables need to be reported alongside the circuit.

Allocation changes which physiological parameters remain recoverable at the same qubit budget, while the mean changes little. Qubits can therefore be allocated according to the parameters of interest, and a single average can hide target-specific changes. Rising learning curves also show that recovery depends on the available training sample.

Clinical analyses address downstream prediction rather than known simulator parameters. Half-range product encoding gave smaller breathiness and PPG age losses than angle-PCA, and the readout-matched classical map lost less than either on these two tasks. The paired intervals describe uncertainty within each dataset.

\section{Limitations}\label{sec:limitations}
\begin{itemize}
\item \textbf{Synthetic scope.} Generators cover selected physiological models and degradations. Results may differ for other generators, extractors and populations.
\item \textbf{Measured recovery.} Held-out $R^2$ depends on observables, the fitted probe and training sample. Learning curves were still rising at the largest tested sizes.
\item \textbf{Allocation and range.} Reallocation is replicated in the benchmark implementation. It changes register widths and feature placement. The earlier range sweep uses a separate implementation and its contrasts apply within that implementation.
\item \textbf{Measurement costs.} Compensated readout includes higher-body Pauli strings. Its analytic restoration is a readout diagnostic. Finite-shot and hardware costs require separate evaluation.
\item \textbf{Evaluation scope.} Fixed quantum maps were evaluated with classical probes in simulation. Product circuits with one- and two-body Pauli readout remain efficient to simulate classically at any width, so the study does not test quantum advantage. Each modality has one clinical prediction dataset. Intervals are pointwise and describe uncertainty within the stated analysis.
\end{itemize}

\section{Future directions}\label{sec:future}
\begin{itemize}
\item \textbf{Hardware readout.} The adjusted observables that restore no-CZ recovery include three-qubit Pauli strings. Their finite-shot cost and noise on quantum hardware should be measured.
\item \textbf{Trainable encoders.} Data re-uploading and trainable rotations \cite{perezsalinas2020} could be tested with the same targets, and qubit allocation could be learned from development data rather than fixed.
\item \textbf{Independent physiological references.} Recordings with separate reference measurements, such as electroglottography for voice or annotated ECG intervals, would test recovery beyond simulation.
\item \textbf{Broader clinical evaluation.} Several datasets per modality would show whether the clinical changes generalise across cohorts and devices.
\end{itemize}

\section{Conclusion}\label{sec:conclusion}
Physiological parameter recovery varied across the tested few-qubit encoders, rotation settings and measured observables. A dimension-matched linear PCA and half-range product encoding kept most raw recovery, while angle-PCA lost most of it. At a fixed 12-qubit budget, reallocating qubits improved formant recovery at the cost of glottal parameters on two voice test sets. In angle-PCA, the loss from CZ gates depended on the measured observables, and adjusted observables restored it. Encoder comparisons should therefore report which parameters remain recoverable under the specified circuit, measurements and probe, together with clinical changes and paired intervals.

\section*{Ethics statement}
This study analysed previously published datasets released for research use (Section~\ref{sec:realm}). The datasets were used under their respective licences and data-use terms. No participants were recruited and no new data were collected for this work.

\section*{Acknowledgement:}  This work was supported by an Australian Research Council Linkage Grant LP240200648

	\section*{Declaration of competing interest}
	The authors declare no competing interests.

	\section*{Declaration of generative AI and AI-assisted technologies in the writing process}
	During preparation of this work, the authors used OpenAI Codex to improve language style, identify and correct typos, and enhance the readability of some sections.

	\section*{Data and code availability}
Section~\ref{sec:datasets} identifies the original datasets and their providers. Analysis code is available at \url{https://github.com/DeepakBolleddu/quantum_encoding}. The synthetic datasets and saved analysis results have been deposited in Zenodo under DOI \url{https://doi.org/10.5281/zenodo.24452217}. The study protocol and multimodal update are available at \url{https://doi.org/10.17605/OSF.IO/M7TKG}. Appendix~\ref{app:figure-reproduction} identifies the result files and commands used to generate Figures~\ref{fig:angle-ablation}, \ref{fig:benchmark-allocation} and~\ref{fig:clinical-paired}.

\appendix
	\renewcommand{\thefigure}{A\arabic{figure}}\setcounter{figure}{0}
	\renewcommand{\thetable}{A\arabic{table}}\setcounter{table}{0}
	\section{Synthetic signal models}\label{app:generators}
	\emph{Sampling.} Latin-hypercube sampling stratifies draws over each parameter range. Each item has a fixed random seed. The held-out sets use different seeds and source identifiers offset by 100{,}000. Development sets contain 2{,}000--4{,}500 items and held-out sets contain 1{,}000--2{,}250 items (Table~\ref{tab:datasets}).
	
	\emph{Voice (S1).} The vocal folds are represented by the Liljencrants--Fant model \cite{fant1985}, which writes the derivative of glottal air flow within one cycle of period $T_0 = 1/F_0$ as a rising exponential sinusoid up to the instant of maximum closing speed, followed by an exponential return given by Eq.~\eqref{eq:voice-flow}.
	\begin{equation}\label{eq:voice-flow}
		\dot g(t) = \begin{cases} E_0\, e^{\alpha t} \sin(\omega_g t), & 0 \le t < t_e,\\[2pt] -\dfrac{E_e}{\varepsilon\, t_a}\big(e^{-\varepsilon (t - t_e)} - e^{-\varepsilon (t_c - t_e)}\big), & t_e \le t < t_c, \end{cases}
	\end{equation}
	Here $t_c = T_0$ and $\omega_g = \pi / t_p$. We recover three parameters from the timing of this pulse. The open quotient $\mathrm{OQ} = t_e / T_0$ is the fraction of the cycle during which the folds are open. The speed quotient $\mathrm{SQ} = t_p / (t_e - t_p)$ is the ratio of opening to closing time. The return phase $T_a = t_a / T_0$ is how gradually the folds close. Given $(F_0, \mathrm{OQ}, \mathrm{SQ}, T_a)$ the constants $E_0, \alpha, \varepsilon$ follow from the requirement that net flow over a cycle be zero and that the pulse be continuous. Jitter and shimmer perturb $T_0$ and $E_e$ cycle by cycle. Aspiration adds noise shaped by the glottal opening. The vocal tract is a cascade of six second-order resonators at the formant frequencies and bandwidths of ten vowels, each scaled by a random factor within $\pm15$\%, followed by lip-radiation differentiation. A second generator, the two-mass vocal-fold model \cite{steinecke1995}, produces irregular and bifurcating voice from mechanical parameters (asymmetry and subglottal pressure) and is used to test that the extractors hold outside the LF family.
	
	\emph{ECG (S2).} ECGSYN \cite{ecgsyn} drives a point around a unit circle at the instantaneous heart rate and lets the ECG voltage $z$ be pulled toward a sum of five Gaussian bumps placed at fixed angles $\theta_i$ on the circle, one for each of the P, Q, R, S and T waves. Equation~\eqref{eq:ecgsyn} gives the voltage dynamics.
	\begin{equation}\label{eq:ecgsyn}
		\begin{aligned}\dot z &= -\sum_{i \in \{P,Q,R,S,T\}} a_i\, \Delta\theta_i\, \exp\!\big(-\Delta\theta_i^2 / 2 b_i^2\big) - (z - z_0),\\ \Delta\theta_i &= (\theta - \theta_i) \bmod 2\pi .\end{aligned}
	\end{equation}
	Each wave has an amplitude $a_i$, a width $b_i$ and a position $\theta_i$, which are the parameters we set. The beat-to-beat interval series is generated with a power spectrum containing a low- and a high-frequency peak whose ratio is the LF/HF parameter and whose spread is the heart-rate variability. Because the voltage a wave contributes scales with $a_i b_i^2$, we read back the effective amplitude ratios $a_i b_i^2 / a_R b_{QRS}^2$, the widths $b_i$, and the inter-wave phases ($\theta_T - \theta_Q$ for QT, $\theta_R - \theta_P$ for PR), alongside heart rate, its variability and LF/HF.
	
	\emph{PPG (S3).} Equation~\eqref{eq:ppg-pulse} models each pulse as the sum of a systolic and a reflected diastolic Gaussian.
	\begin{equation}\label{eq:ppg-pulse}
		p(t) = \exp\!\big(-(t - t_s)^2 / 2 w_s^2\big) + \mathrm{RI}\, \exp\!\big(-(t - t_s - t_d)^2 / 2 w_d^2\big),
	\end{equation}
	The crest time $t_s$, the systolic width $w_s$, the reflection index RI and the diastolic delay $t_d$ are set by the model. A notch of chosen depth and timing is carved between the two. Pulses are placed at beat intervals generated as for the ECG, and the whole train is amplitude-modulated by a sinusoid at the respiratory rate with the chosen modulation depth.
	
	\emph{EEG (S4).} The Jansen--Rit model \cite{jansenrit} describes a patch of cortex as three interacting populations (pyramidal cells, excitatory and inhibitory interneurons). Equation~\eqref{eq:eeg-dynamics} gives the second-order excitatory and inhibitory dynamics.
	\begin{equation}\label{eq:eeg-dynamics}
		\begin{aligned}\ddot y &= A a\, S(v) - 2a\, \dot y - a^2 y \quad\text{(excitatory)},\\ \ddot y &= B b\, S(v) - 2b\, \dot y - b^2 y \quad\text{(inhibitory)}.\end{aligned}
	\end{equation}
	The function $S(v) = 2 e_0 / (1 + e^{r (v_0 - v)})$ converts potential to firing rate and the populations are coupled with strengths $C_1 \dots C_4$ proportional to a single connectivity constant $C$. The pyramidal population also receives external input drawn as Gaussian noise with mean $p$ and standard deviation $\sigma_p$. The simulated EEG is the difference of the two post-synaptic potentials on the pyramidal cells. The parameters we set and read back are the synaptic gains $A$ and $B$, the rate constants $a$ and $b$, the connectivity $C$, and the input mean and spread. Their ratio $A/B$ is the excitation--inhibition balance. We integrate at 1 kHz, discard a 5-s transient, and keep 30 s at 250 Hz without normalising amplitude, because the gains set it.
	
	\emph{Degradations.} We apply five signal-specific degradations to each clean item. Voice conditions include pink noise at 20, 10 and 0 dB SNR and simulated rooms with reverberation times of 0.3 and 0.8 s. ECG conditions include three noise levels, 50 Hz powerline interference and baseline wander. PPG conditions use noise, motion artefacts and wander. EEG conditions use noise, powerline interference and eye-blink artefacts. We extract descriptors independently for each condition and use the same source-ID splits across conditions to evaluate transfer from clean to degraded signals.
	
	The generator provides a known reference for each target in Table~\ref{tab:glossary}. The simulated signals cover selected physiological ranges and degradations. Their descriptor count may exceed the effective dimension of the data, which motivates testing the capacity bound at the register level.

	\section{Additional results}\label{app:results}
	This appendix gives the full tables behind the main-text figures, in the order of the research questions.

	\subsection{RQ1: target-level recovery}
	\input{tables/synthetic}
	\FloatBarrier
	\begin{figure}[!htbp]\centering\includegraphics[width=\linewidth,height=.64\textheight,keepaspectratio]{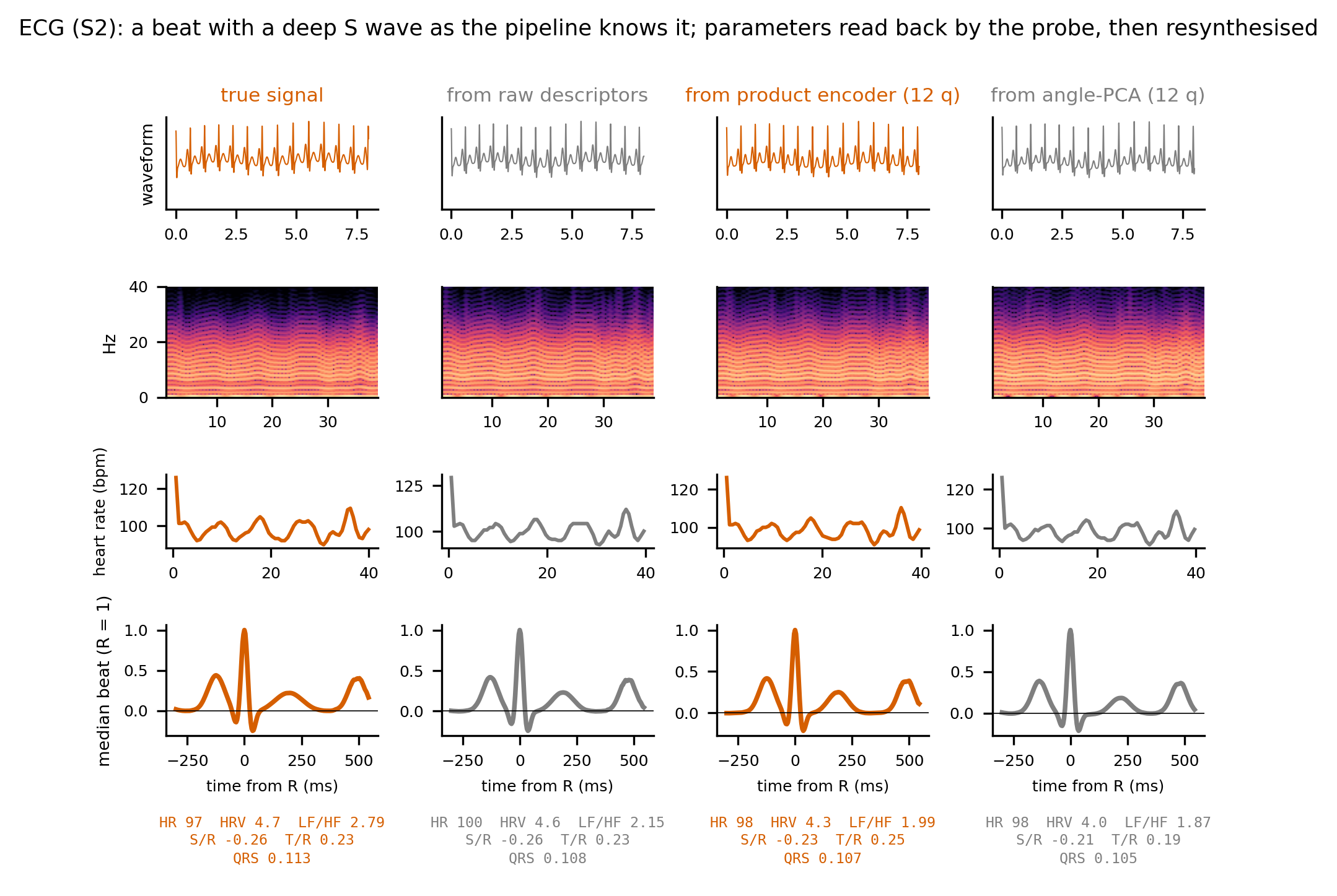}
		\caption{Illustrative ECG resynthesis from parameters decoded from raw descriptors and the two encoded representations, using the original generator seed.}\label{app:recon_ecg}
	\end{figure}
	\begin{figure}[!htbp]\centering\includegraphics[width=\linewidth,height=.64\textheight,keepaspectratio]{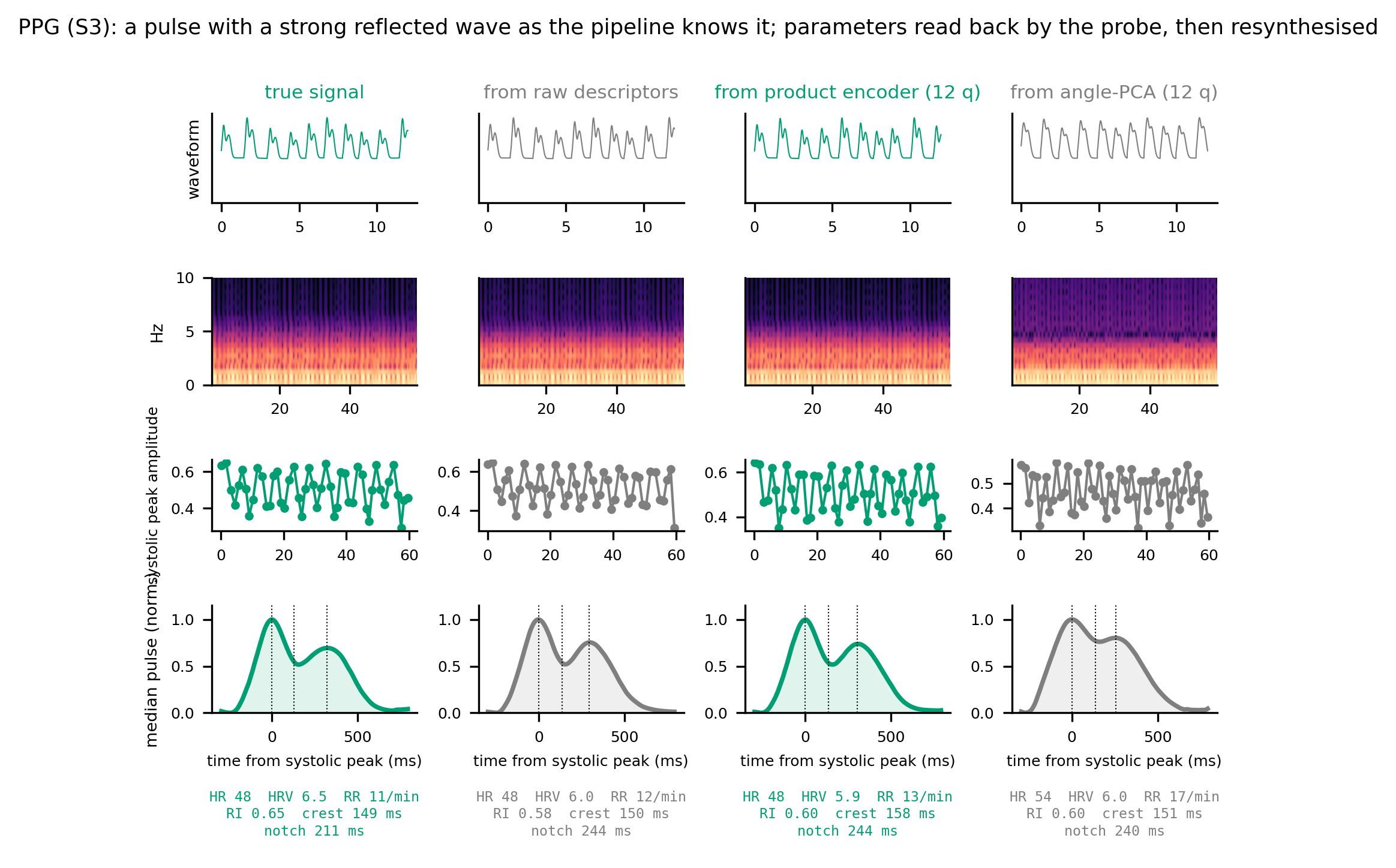}
		\caption{Illustrative PPG resynthesis from parameters decoded from raw descriptors and the two encoded representations, using the original generator seed.}\label{app:recon_ppg}
	\end{figure}
	\begin{figure}[!htbp]\centering\includegraphics[width=\linewidth,height=.64\textheight,keepaspectratio]{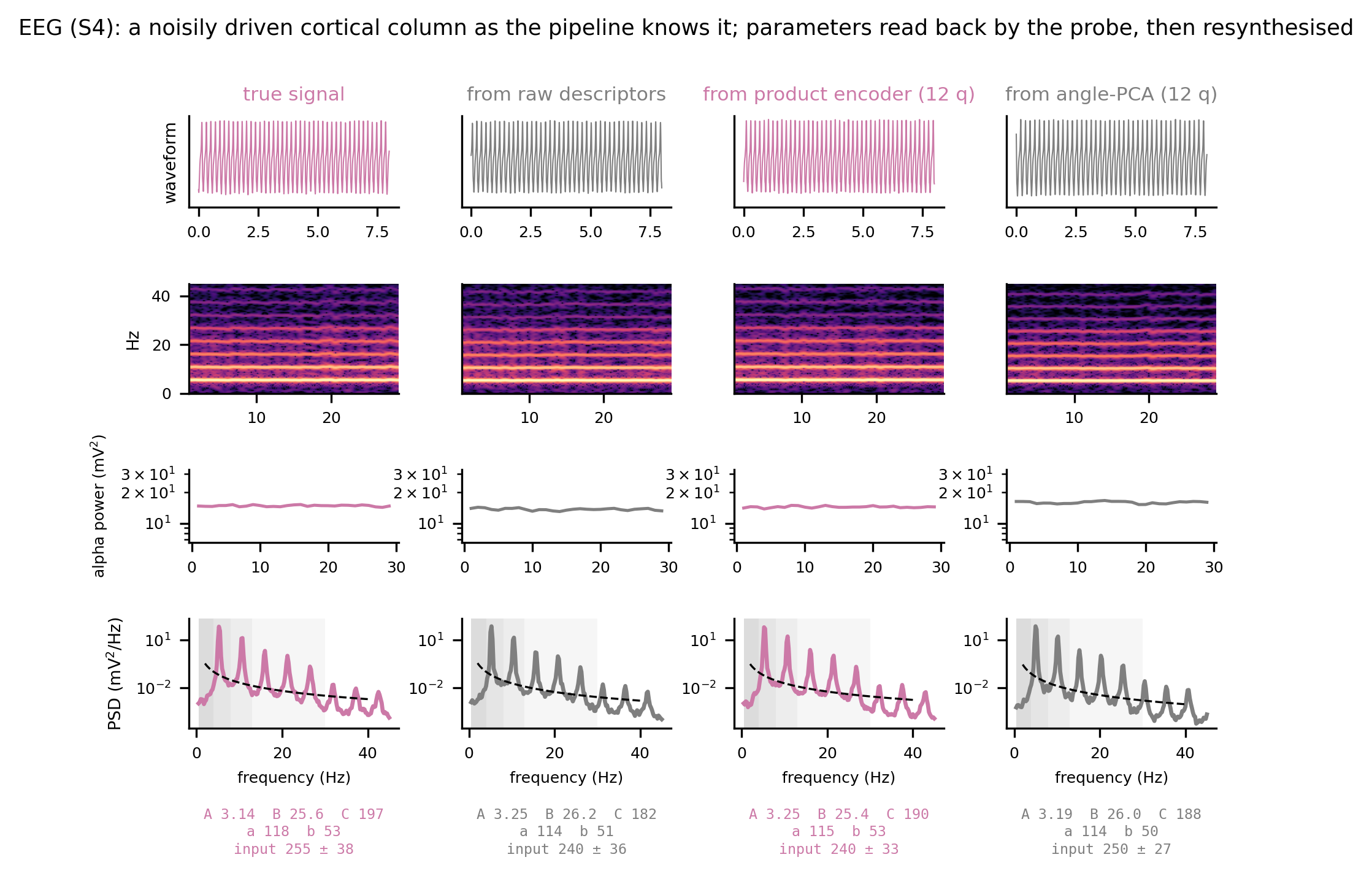}
		\caption{Illustrative EEG resynthesis from parameters decoded from raw descriptors and the two encoded representations, using the original generator seed.}\label{app:recon_eeg}
	\end{figure}
	
	\begin{figure}[!htbp]\centering\includegraphics[width=\linewidth,height=.67\textheight,keepaspectratio]{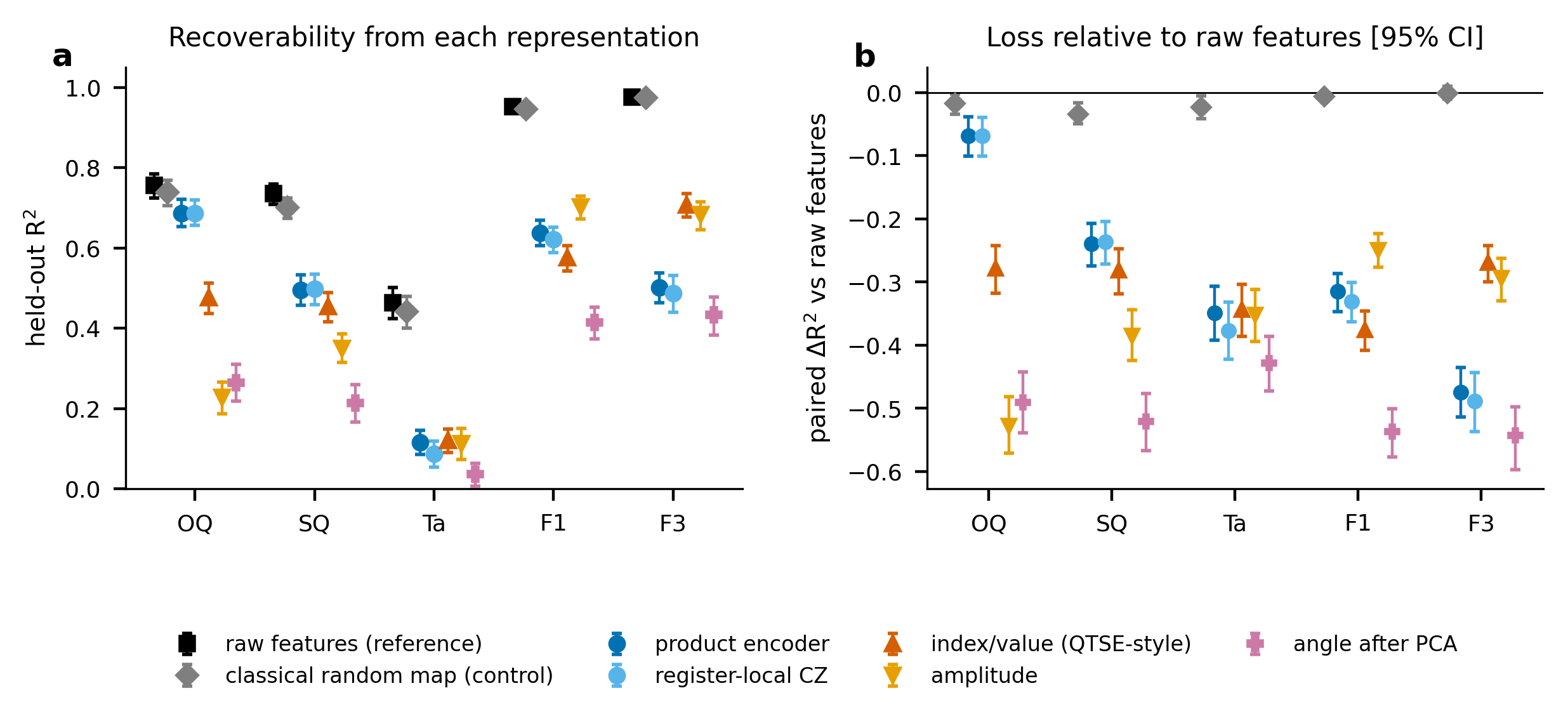}
		\caption{Voice read-back by encoding variant at the nominal 12-qubit budget.}\label{app:variants}
	\end{figure}
	\FloatBarrier

	\subsection{RQ2: rotation range, allocation and budget}
	\input{tables/sweep_summary}
	\input{tables/benchmark_allocation}
	\FloatBarrier
	\input{tables/budget}
	\begin{figure}[!htbp]\centering\includegraphics[width=\linewidth,height=.67\textheight,keepaspectratio]{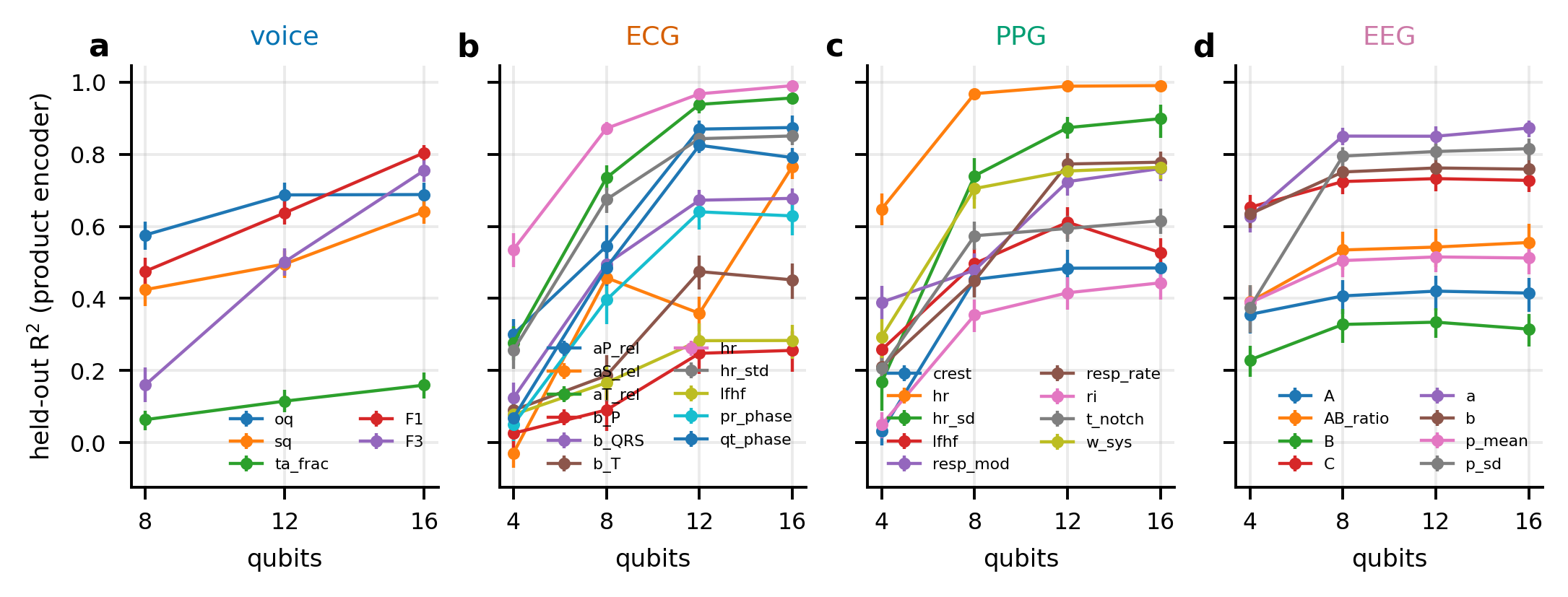}
		\caption{Synthetic read-back curves across requested qubit budgets.}\label{app:curves}
	\end{figure}
	\FloatBarrier

	\subsection{RQ3: clinical prediction}
	\input{tables/clinical_paired}
	\FloatBarrier
	\input{tables/clinical}
	\FloatBarrier

	\subsection{Robustness}
	\begin{figure}[!htbp]\centering\includegraphics[width=\linewidth,height=.67\textheight,keepaspectratio]{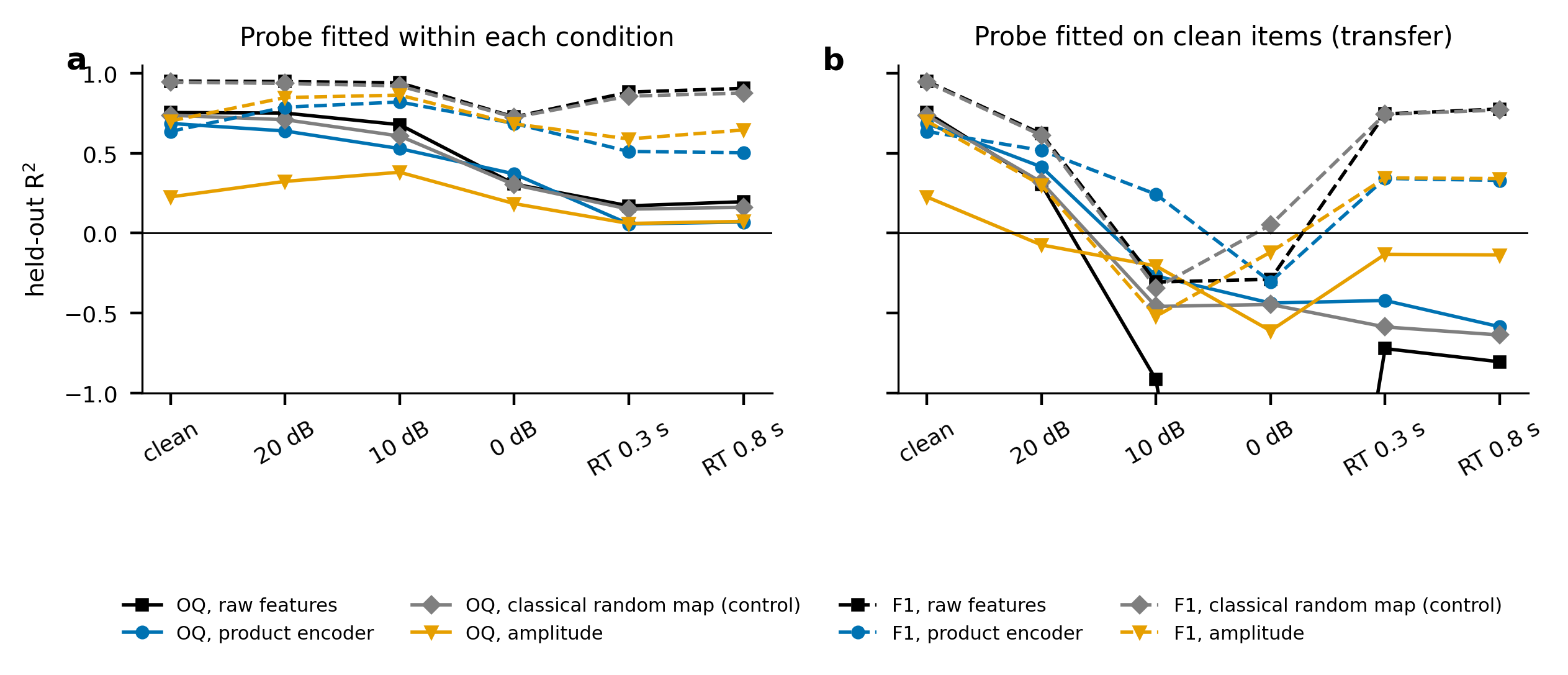}
		\caption{Voice read-back under degradation and clean-to-degraded transfer.}\label{app:transfer}
	\end{figure}
	\begin{figure}[!htbp]\centering\includegraphics[width=\linewidth,height=.67\textheight,keepaspectratio]{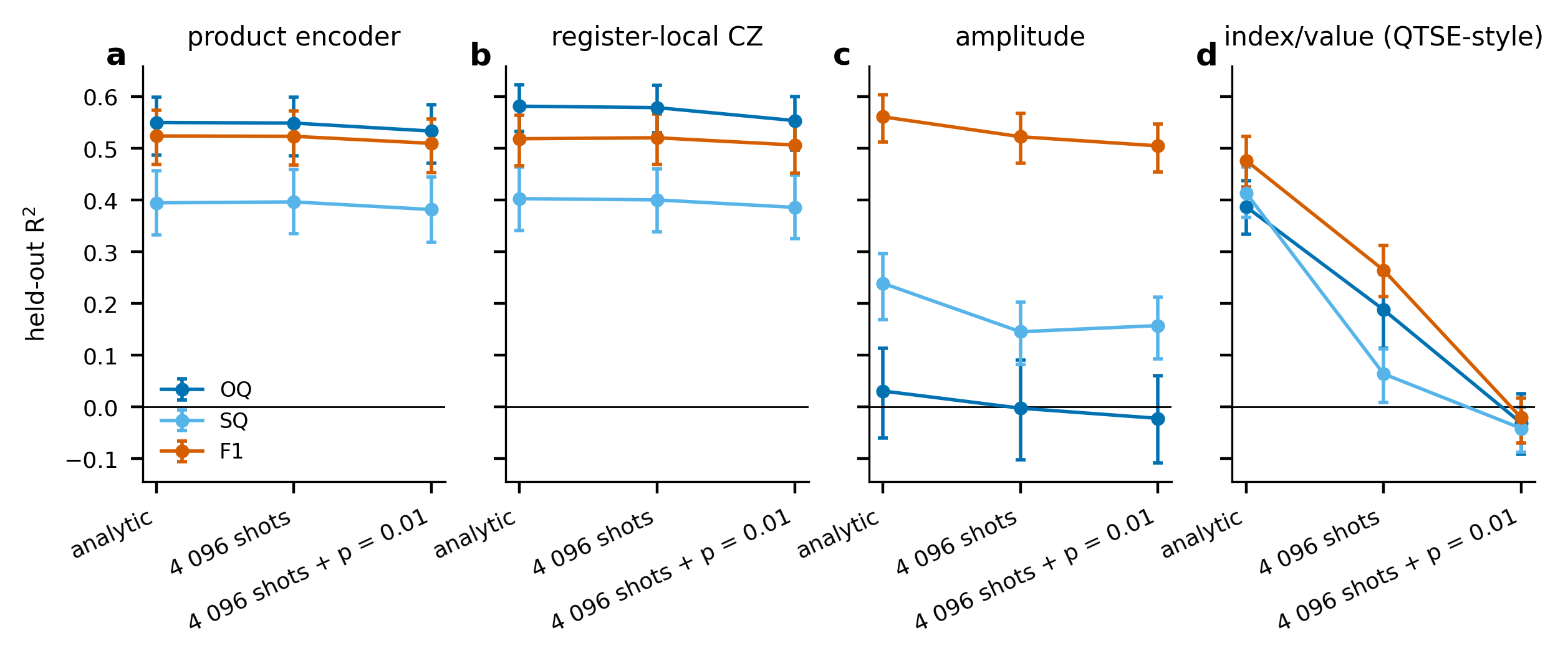}
		\caption{Voice read-back under finite shots and simulated noise.}\label{app:noise}
	\end{figure}
	\begin{table}[!htbp]
		\centering\small
		\caption{\textbf{Active qubits and readout size for the physiological-input benchmark.} Entries are qubits and measured features at the nominal 12-qubit budget. Both classical controls produce 102 features.}\label{tab:active-width}
		\begin{tabular}{lccc}
			\toprule
			Modality & Amplitude & Index/value & \makecell{Product, register-local CZ\\and angle-PCA}\\
			\midrule
			Voice & 6 / 33 & 7 / 42 & 12 / 102\\
			ECG & 5 / 25 & 6 / 33 & 12 / 102\\
			PPG & 5 / 25 & 6 / 33 & 12 / 102\\
			EEG & 5 / 25 & 6 / 33 & 12 / 102\\
			\bottomrule
		\end{tabular}
	\end{table}
	
	\begin{table}[!htbp]
		\centering\small
		\caption{\textbf{Product-encoder recovery and capacity heuristics at nominal 12 qubits.} Entries average per-target values for raw $R^2>0.05$. Relative change divides the paired difference by the raw score. The heuristics estimate retention using descriptor count or the participation ratio.}\label{tab:capacity-summary}
		\begin{tabular}{lrrrrr}
			\toprule
			Modality & Targets & $\Delta R^2$ & Relative change & \makecell{Count\\heuristic} & \makecell{Participation\\heuristic}\\
			\midrule
			Voice & 5 & -0.29 & -0.40 & 0.64 & 0.90\\
			ECG & 11 & -0.14 & -0.19 & 0.91 & 1.00\\
			PPG & 9 & -0.07 & -0.09 & 1.00 & 1.00\\
			EEG & 8 & -0.04 & -0.06 & 1.00 & 1.00\\
			\bottomrule
		\end{tabular}
	\end{table}
	
	\begin{table}[!htbp]
		\centering\small
		\caption{\textbf{Probe learning curves.} Mean held-out $R^2$ across benchmark targets and three development subsamples at each available size. The representation is held fixed.}\label{tab:probe-size}
		\begin{tabular}{lrrrrr}
			\toprule
			Modality & Items & Product & Angle-PCA & Classical $2Q$ & \makecell{Classical\\matched output}\\
			\midrule
Voice & 300 & 0.279 & 0.024 & 0.477 & 0.633\\
Voice & 600 & 0.376 & 0.105 & 0.552 & 0.682\\
Voice & 1200 & 0.438 & 0.204 & 0.611 & 0.724\\
Voice & 2400 & 0.500 & 0.272 & 0.653 & 0.757\\
ECG & 300 & 0.436 & 0.067 & 0.483 & 0.653\\
ECG & 600 & 0.523 & 0.204 & 0.563 & 0.705\\
ECG & 1200 & 0.604 & 0.295 & 0.630 & 0.745\\
PPG & 300 & 0.486 & 0.151 & 0.519 & 0.623\\
PPG & 600 & 0.580 & 0.259 & 0.588 & 0.676\\
PPG & 1200 & 0.655 & 0.342 & 0.643 & 0.721\\
EEG & 300 & 0.416 & 0.248 & 0.413 & 0.526\\
EEG & 600 & 0.512 & 0.375 & 0.531 & 0.587\\
EEG & 1200 & 0.588 & 0.454 & 0.594 & 0.628\\
\bottomrule
		\end{tabular}
	\end{table}
	
	\begin{table}[!htbp]
		\centering\small
		\caption{\textbf{Sensitivity to training subsets and generator seeds.} Entries average target-level sample SDs. Subset results use five development training subsets with a fixed test set. Generator results use three development evaluations. NA indicates no corresponding analysis.}\label{tab:seed-sensitivity}
		\begin{tabular}{lrrr}
			\toprule
			Modality & \makecell{Product\\training subsets} & \makecell{Product\\generator seeds} & \makecell{Angle-PCA\\generator seeds}\\
			\midrule
Voice & 0.0042 & \textit{NA} & \textit{NA}\\
ECG & 0.0062 & 0.0212 & 0.0477\\
PPG & 0.0046 & 0.0211 & 0.0251\\
EEG & 0.0064 & 0.0241 & 0.0519\\
\bottomrule
		\end{tabular}
	\end{table}
	
	\FloatBarrier

	\section{Target-level diagnostics}
	\input{tables/folding_targets}
	\input{tables/capacity_targets}
	\FloatBarrier

	\section{Documented predictions}\label{app:predictions}
	\begin{table}[!htb]
		\caption{\textbf{Documented predictions and saved outcomes.} Voice predictions are labelled P or E and multimodal predictions are labelled M (Section~\ref{sec:prereg}). Pass counts refer to parameters meeting the stated criterion in the original prediction-specific evaluations. E1 and E4 refer to the original full-range, nominal 12-qubit voice benchmark with the narrower probe grid (Table~\ref{tab:heat_synth}), rather than the later half-range or wider-grid controls.}\label{tab:registered}
		\footnotesize
		\begin{tabularx}{\linewidth}{@{}lYY@{}}
			\toprule
			ID & Prediction (as written) & Outcome\\
			\midrule
			P1 & spectral summaries recover OQ, SQ worse than physiological descriptors & supported\\
			P2 & product(physiological) $>$ product(spectral) for OQ at 12 qubits & supported (0.69 vs 0.12--0.14)\\
			E1 & every encoding loses OQ, SQ, Ta, F1, F3 vs raw & supported (25/25 cells)\\
			E2 & monotone gain 8 $\to$ 12 $\to$ 16 qubits & supported for F1, SQ, F3, Ta. OQ saturates at 12\\
			E3 & entanglement does not change OQ & supported for register-local CZ in the product encoder (Table~\ref{tab:heat_synth})\\
			E4 & Ta unreadable after any encoding ($R^2\le0.20$) & supported in the original full-range 12-qubit benchmark ($\le0.12$). The later half-range product control reached 0.303 (Table~\ref{tab:capacity-targets}).\\
			E5 & index/value more fragile than amplitude under shots & supported under noise and partly under shots alone\\
			E6 & reverberation collapses raw OQ, not F1 & supported (0.17 vs 0.88)\\
			E7 & no clean-to-degraded transfer for OQ & supported\\
			E8 & $p=0.01$ noise costs product encoder $>0.10$ & \textbf{not supported} ($-0.02$). Led to analysis of the depolarising channel.\\
			P4 & at $2n_R\ge d_R$ product encoder within 0.05 of raw & supported for formants only. Led to the rotation-range controls.\\
			P5 & $|\theta|<\pi/2$ closes the source gap & halves the OQ/SQ gap at 24 qubits on an 800-item development subsample. Closes it at 16 qubits with the full development set\\
			\midrule
			M1 & no capacity loss at 12 qubits for listed parameters & ECG 0/2, PPG 4/9, EEG 3/3 within $[-0.08,0]$. The failing targets were examined in the rotation-range controls\\
			M2 & every parameter loses $>0.15$ at 4 qubits & ECG 11/11, PPG 9/9, EEG 5/8\\
			M3 & monotone 4 $\to$ 8 $\to$ 12 and flat 12 $\to$ 16 for lossless registers & 10/11, 9/9, 8/8. Flat 2/2, 8/9, 3/3\\
			M4 & product = register-local CZ within 0.05 & 42/44, 36/36, 32/32\\
			M5 & physiological $>$ prior-art on morphology parameters & ECG 4/12, PPG 1/6, EEG 6/6. \textbf{Not supported as written}\\
			M6 & noise costs product $<0.05$, index/value $>0.20$ & supported in all three\\
			\botrule
		\end{tabularx}
	\end{table}
	\FloatBarrier

\clearpage
\section{Reproducing the follow-up figures}\label{app:figure-reproduction}
Run the commands below from the analysis project root using the environment described in the code repository. Extract \path{analysis-results.zip} and place its \path{results/} directory at the project root. The commands redraw figures from saved outputs without fitting models. Output filenames use the analysis names and correspond to the numbered figures through the references below.

\paragraph{Figure~\ref{fig:angle-ablation}. CZ and readout ablation}
The inputs are \path{paired_contrasts.csv} and \path{COMPLETE} in each of \path{results/review_angle_voice/}, \path{results/review_angle_ecg/}, \path{results/review_angle_ppg/} and \path{results/review_angle_eeg/}. Each contrast file supplies the target, compared conditions, paired change and interval endpoints in columns \path{target}, \path{a}, \path{b}, \path{d_r2}, \path{lo} and \path{hi}.
{\footnotesize
\begin{verbatim}
python -m probe.make_fig_reviewer --experiment angle \
  --run voice=results/review_angle_voice \
  --run ECG=results/review_angle_ecg \
  --run PPG=results/review_angle_ppg \
  --run EEG=results/review_angle_eeg \
  --out figures/reviewer
\end{verbatim}
}
The outputs are \path{figures/reviewer/fig_review_angle.png} and the plotted-value file \path{figures/reviewer/fig_review_angle_values.csv}.

\paragraph{Figure~\ref{fig:benchmark-allocation}. Benchmark voice reallocation}
The inputs are \path{paired_contrasts.csv} and \path{COMPLETE} in \path{results/review_allocation_voice/} and \path{results/review_allocation_voice_fresh/}. The second directory contains the separately generated test set described in Section~\ref{sec:prereg}. The plotting label ``replication'' identifies this comparison and does not imply that the set was previously unexamined.
{\footnotesize
\begin{verbatim}
python -m probe.make_fig_reviewer --experiment allocation \
  --run original=results/review_allocation_voice \
  --run replication=results/review_allocation_voice_fresh \
  --out figures/reviewer
\end{verbatim}
}
The outputs are \path{figures/reviewer/fig_review_allocation.png} and \path{figures/reviewer/fig_review_allocation_values.csv}.

\paragraph{Figure~\ref{fig:clinical-paired}. Clinical prediction changes}
The inputs are \path{features/pvqd/encoded_clinical_full.csv}, \path{features/pvqd/encoded_clinical_half.csv}, and \path{clinical_consequence.csv} and \path{clinical_consequence_half.csv} in each of \path{features/ptbxl/}, \path{features/hbppg/} and \path{features/sleepedf/}. These are aggregate clinical result tables. They are distributed in the \path{features/} directory of the Zenodo record, separately from \path{analysis-results.zip}. The plot uses their \path{d_vs_raw}, \path{d_lo} and \path{d_hi} columns for physiological inputs. They are the same final result tables used for Table~\ref{tab:clin_paired}.
{\footnotesize
\begin{verbatim}
python -m probe.make_clinical_revision --out figures/reviewer
\end{verbatim}
}
The outputs are \path{figures/reviewer/fig_clinical_paired.png} and \path{figures/reviewer/fig_clinical_paired_values.csv}. The same command regenerates the full clinical heatmap from the final CSVs.

\bibliographystyle{elsarticle-num}
	\bibliography{references}
\end{document}

%% file: fig_design.tex
\begin{figure}[!htbp]
\centering
\resizebox{\linewidth}{!}{%
\begin{tikzpicture}[x=1mm,y=1mm,font=\sffamily\scriptsize,
  flow/.style={-{Stealth[length=1.8mm]},line width=.7pt,draw=black!60},
  panel/.style={draw=black!25,rounded corners=2pt,line width=.5pt},
  label/.style={align=center,text width=28mm,font=\sffamily\scriptsize},
  head/.style={align=center,text width=29mm,font=\sffamily\small\bfseries}]
\foreach \x/\tint in {0/blue,33/teal,66/orange,99/violet,132/green}{
  \draw[panel,fill=\tint!5] (\x,0) rectangle ++(30,48);
}
\node[head] at (15,42) {Biosignals};
\node[head] at (48,42) {Descriptors};
\node[head] at (81,42) {Encode};
\node[head] at (114,42) {Measure};
\node[head] at (147,42) {Predict};
\foreach \y/\name/\sigcol in {33/Voice/blue,26/ECG/orange,19/PPG/teal,12/EEG/violet}{
 \node[anchor=east,font=\sffamily\tiny] at (10,\y) {\name};
 \draw[\sigcol!75!black,line width=.65pt] (11,\y) -- (13,\y);
}
\draw[blue!75!black,line width=.7pt] plot[smooth] coordinates {(13,33)(14,33.4)(15,32)(16,34.5)(17,31.7)(18,33.8)(19,33)(20,32.6)(21,34)(22,32.3)(23,33.7)(25,33)};
\draw[orange!75!black,line width=.7pt] (13,26)--(16,26)--(17,27)--(18,26)--(19,26)--(20,24.5)--(21,29)--(22,25)--(23,26)--(25,26);
\draw[teal!75!black,line width=.7pt] plot[smooth] coordinates {(13,19)(15,19)(16,22)(18,20.5)(20,19.7)(21,20.2)(23,19.3)(25,19)};
\draw[violet!75!black,line width=.7pt] plot[smooth] coordinates {(13,12)(14,13)(15,11.5)(17,12.5)(18,11)(19,13.5)(20,12)(22,11.4)(23,12.8)(25,12)};
\node[label] at (15,5) {Synthetic + clinical};
\foreach \y/\sigcol in {31/blue,25/teal,19/orange,13/violet}{
 \foreach \x in {39,44,49,54}{
  \fill[\sigcol!60] (\x,\y) rectangle ++(3.5,3.5);
 }
}
\node[label] at (48,6) {Four physiological\\registers per signal};
\foreach \y in {32,26,20,14}{
 \draw[black!55] (70,\y)--(92,\y);
 \draw[fill=orange!20,draw=orange!70!black] (74,\y-1.8) rectangle ++(4,3.6);
}
\draw[black!70,line width=.6pt] (84,32)--(84,26);
\fill (84,32) circle (.8); \fill (84,26) circle (.8);
\draw[black!70,line width=.6pt] (88,20)--(88,14);
\fill (88,20) circle (.8); \fill (88,14) circle (.8);
\node[label] at (81,6) {Five encoders\\4--16 nominal qubits};
\draw[draw=violet!70!black,fill=white] (105,24) rectangle (123,35);
\draw[violet!70!black] (108,27) arc[start angle=180,end angle=0,radius=6];
\draw[violet!70!black,line width=.9pt] (114,27)--(118,31);
\foreach \x/\height in {106/4,111/8,116/5,121/10}{
 \fill[violet!55] (\x,10) rectangle ++(2.5,\height);
}
\node[label] at (114,5) {Pauli expectations};
\foreach \y in {17,24,31}{
 \foreach \z in {20,28}{\draw[green!40!black,opacity=.45] (138,\y)--(146,\z);}
}
\foreach \y in {20,28}{\draw[green!40!black,opacity=.45] (146,\y)--(155,24);}
\foreach \y in {17,24,31}{\fill[green!50!black] (138,\y) circle (1.1);}
\foreach \y in {20,28}{\fill[green!50!black] (146,\y) circle (1.1);}
\fill[green!50!black] (155,24) circle (1.2);
\node[label] at (147,6) {Fit a classical probe\\on training items};
\foreach \x in {30,63,96,129}{\draw[flow] (\x,24)--++(3,0);}
\draw[flow,draw=gray!70] (48,0)--(48,-8)--(147,-8)--(147,0);
\node[fill=white,inner sep=2pt,font=\sffamily\scriptsize] at (96,-8) {Raw descriptors + classical controls};
\draw[flow] (147,0)--(147,-17)--(124,-17);
\draw[flow] (147,-17)--(147,-37)--(124,-37);
\draw[panel,fill=blue!5] (37,-25) rectangle (124,-12);
\node[font=\sffamily\scriptsize\bfseries,anchor=west] at (41,-16) {Synthetic recovery};
\node[anchor=west] at (41,-21) {Predict 33 known generator parameters};
\draw[panel,fill=teal!5] (37,-45) rectangle (124,-32);
\node[font=\sffamily\scriptsize\bfseries,anchor=west] at (41,-36) {Clinical prediction};
\node[anchor=west] at (41,-41) {Breathiness, age, ECG abnormality, sleep stage};
\draw[flow] (37,-18)--(30,-18);
\draw[flow] (37,-38)--(30,-38);
\draw[panel,fill=purple!6] (0,-45) rectangle (30,-12);
\draw[gray,densely dotted] (15,-17)--(15,-33);
\draw[blue!75!black,line width=.9pt] (5,-21)--(13,-21);
\fill[blue!75!black] (9,-21) circle (1);
\draw[teal!75!black,line width=.9pt] (10,-29)--(23,-29);
\fill[teal!75!black] (17,-29) circle (1);
\node[label] at (15,-39) {Paired score changes\\95\% intervals};
\end{tikzpicture}%
}
\caption{\textbf{Study workflow.} Schematic waveforms represent voice, ECG, PPG and EEG. Synthetic signals have known physiological parameters. Descriptors enter quantum encoders or raw and classical reference paths. Classical probes are fitted using training items. Evaluation measures recovery of generator parameters on synthetic test sets and prediction performance on participant-disjoint clinical data. Paired comparisons use the same evaluation items for each representation. The circuit and probe icons illustrate the stages rather than a particular gate layout or model architecture.}
\label{fig:design}
\end{figure}

%% file: fig_encoders.tex
\begin{figure}[!htbp]
	\centering
	\resizebox{\linewidth}{!}{%
		\begin{tikzpicture}[
			x=1mm,y=1mm,font=\sffamily\small,
			heading/.style={font=\sffamily\footnotesize\bfseries},
			card/.style={draw,rounded corners=2pt,align=center,minimum height=9mm,inner sep=2pt},
			quantum/.style={card,draw=orange!65!black,fill=orange!12,text width=81mm},
			classical/.style={card,draw=black!45,fill=black!5,text width=81mm},
			raw/.style={card,draw=blue!55!black,fill=blue!8,text width=81mm},
			count/.style={card,draw=purple!55!black,fill=purple!9,minimum width=13mm},
			flow/.style={draw=black!55,line width=.6pt,-{Stealth[length=1.5mm]}},
			rail/.style={draw=black!55,line width=.6pt}
			]
			\node[card,draw=blue!55!black,fill=blue!8,text width=25mm] (input) at (11,-53)
			{\textbf{Voice input}\\33 descriptors\\in four registers};
			\node[heading] at (77,8) {Representation used for prediction};
			\node[heading,align=center] at (129,8) {Features\\to probe};
			\foreach \y/\name/\detail/\nfeatures/\style in {
				0/{Product}/{12 qubits, register rotations, state dimension $\leq 24$}/102/quantum,
				-12/{Register-local CZ}/{12 qubits, register rotations with local CZ gates}/102/quantum,
				-24/{Angle-PCA}/{12 principal components, then $R_Y$ and CZ on 12 qubits}/102/quantum,
				-36/{Amplitude}/{33 normalised entries in 64 slots on 6 qubits}/33/quantum,
				-48/{Index/value}/{16 levels per descriptor, 6 index qubits and 1 value qubit}/42/quantum,
				-62/{Readout-matched control}/{Random projection to 102, then $\tanh$}/102/classical,
				-74/{Random-24 control}/{Random projection to 24, then nonlinear expansion}/102/classical,
				-86/{Nonlinear PCA-24}/{24 principal components, then nonlinear expansion}/102/classical,
				-98/{Linear PCA-24}/{24 principal components passed directly to the probe}/24/classical,
				-110/{Raw baseline}/{Descriptors passed directly to the probe}/33/raw%
			}{
				\node[\style] (path) at (77,\y) {\textbf{\name}\\{\footnotesize \detail}};
				\node[count] (size) at (129,\y) {\textbf{\nfeatures}};
				\draw[flow] (31,\y) -- (path.west);
				\draw[flow] (path.east) -- (size.west);
				\draw[rail] (size.east) -- (141,\y);
			}
			\draw[rail] (31,0) -- (31,-110);
			\draw[flow] (input.east) -- (31,-53);
			\draw[rail] (141,0) -- (141,-110);
			\node[card,draw=purple!55!black,fill=purple!9,text width=24mm] (probe) at (159,-53)
			{\textbf{Probe fitted\\for each path}};
			\draw[flow] (141,-53) -- (probe.west);
			\node[card,draw=green!45!black,fill=green!10,text width=24mm] (target) at (159,-78)
			{\textbf{Predicted\\physiology}\\e.g., open quotient\\and formants};
			\draw[flow] (probe.south) -- (target.north);
		\end{tikzpicture}%
	}
	\caption{\textbf{From voice descriptors to physiological predictions.}
		The encoding and probing steps apply to all four biosignals. Voice is shown here because the descriptor, active-qubit and readout counts depend on the signal. Each path receives the same voice input and has its own fitted probe. For quantum paths, the feature count is the number of single-qubit Pauli and pairwise $ZZ$ expectations at the nominal 12-qubit budget. The separate ablation in Table~\ref{tab:angle-ablation} changes the CZ chain and uses compensated observables that can include higher-body strings. The product state has at most 24 dimensions (Proposition~1) and yields 102 readout features. We assess recovery by comparing each probe's predictions with the known generator parameters and its score with the raw baseline.}
	\label{fig:encoders}
\end{figure}

%% file: tables/mechanism_summary.tex
\begin{table}[!htbp]
\centering\small\setlength{\tabcolsep}{3pt}
\caption{\textbf{Recovery at the nominal 12-qubit budget.} The upper panel shows signed percentage changes relative to raw $R^2$, with absolute changes in parentheses. Negative values indicate lower recovery. The lower panel gives scores, with scores on the second test sets in parentheses. Means use five voice, eleven ECG, nine PPG and eight EEG targets. All conditions use the wider kernel-ridge grid. PCA-24 uses $\min(24,d)$ components for descriptor count $d$, giving 24, 24, 22 and 24 components in voice, ECG, PPG and EEG. Nonlinear expansions produce 102 features.}\label{tab:bottleneck}
\begin{tabularx}{\linewidth}{@{}Ycccc@{}}
\toprule
Representation & Voice & ECG & PPG & EEG\\
\midrule
\multicolumn{5}{@{}l}{\textit{Change from raw on the original test sets}}\\
Product, half range & \makecell{\textbf{-15.1\%}\\(-0.120)} & \makecell{\textbf{-4.2\%}\\(-0.034)} & \makecell{\textbf{+0.03\%}\\(+0.0002)} & \makecell{\textbf{-1.9\%}\\(-0.013)}\\
Product, full range & \makecell{\textbf{-34.6\%}\\(-0.276)} & \makecell{\textbf{-15.3\%}\\(-0.122)} & \makecell{\textbf{-7.1\%}\\(-0.054)} & \makecell{\textbf{-3.9\%}\\(-0.026)}\\
Linear PCA-24 & \makecell{\textbf{-1.9\%}\\(-0.015)} & \makecell{\textbf{-1.5\%}\\(-0.012)} & \makecell{\textbf{-0.5\%}\\(-0.004)} & \makecell{\textbf{-6.1\%}\\(-0.041)}\\
Random-24 nonlinear & \makecell{\textbf{-15.1\%}\\(-0.120)} & \makecell{\textbf{-13.9\%}\\(-0.111)} & \makecell{\textbf{-10.8\%}\\(-0.082)} & \makecell{\textbf{-1.4\%}\\(-0.009)}\\
Angle-PCA & \makecell{\textbf{-66.8\%}\\(-0.533)} & \makecell{\textbf{-56.7\%}\\(-0.451)} & \makecell{\textbf{-49.6\%}\\(-0.379)} & \makecell{\textbf{-20.3\%}\\(-0.135)}\\
\midrule
\multicolumn{5}{@{}l}{\textit{Mean held-out $R^2$ on original and second test sets}}\\
Raw descriptors & 0.798 (0.785) & 0.796 (0.795) & 0.764 (0.758) & 0.667 (0.652)\\
Linear PCA-24 & 0.782 (0.768) & 0.785 (0.783) & 0.760 (0.761) & 0.626 (0.624)\\
PCA-24 nonlinear expansion & 0.706 (0.686) & 0.719 (0.717) & 0.693 (0.687) & 0.653 (0.632)\\
Random-24 nonlinear expansion & 0.677 (0.654) & 0.686 (0.691) & 0.682 (0.676) & 0.657 (0.634)\\
Register-wise nonlinear expansion & 0.659 (0.651) & 0.694 (0.703) & 0.688 (0.664) & 0.627 (0.608)\\
Product, full range & 0.522 (0.517) & 0.674 (0.682) & 0.710 (0.699) & 0.640 (0.626)\\
Product, half range & 0.678 (0.669) & 0.763 (0.771) & 0.764 (0.758) & 0.654 (0.635)\\
\bottomrule
\end{tabularx}
\end{table}

%% file: tables/angle_ablation.tex
\begin{table}[!htbp]
\centering\small\setlength{\tabcolsep}{3pt}
\caption{\textbf{Angle-PCA ablation with shared inputs.} Mean held-out $R^2$ across benchmark targets. PCA is fitted once on development data. Periodic and circuit conditions use the same projected components and benchmark angle scaling. Circuit readouts have 102 features. Compensated observables include higher-body Pauli strings. All conditions use the same probe selection procedure.}\label{tab:angle-ablation}
\begin{tabularx}{\linewidth}{@{}Ycccc@{}}
\toprule
Representation & Voice & ECG & PPG & EEG\\
\midrule
Raw descriptors & 0.798 & 0.796 & 0.764 & 0.667\\
PCA-12 directly to probe & 0.682 & 0.651 & 0.703 & 0.617\\
Sine--cosine of fixed PCA angles & 0.524 & 0.540 & 0.613 & 0.579\\
$R_Y$, no CZ, standard readout & 0.469 & 0.515 & 0.566 & 0.561\\
$R_Y$--CZ, standard readout & 0.265 & 0.345 & 0.385 & 0.532\\
$R_Y$--CZ, compensated readout & 0.469 & 0.515 & 0.566 & 0.561\\
\bottomrule
\end{tabularx}
\end{table}

%% file: tables/literature.tex
\begingroup
\footnotesize
\setlength{\tabcolsep}{4pt}
\setlength{\LTcapwidth}{\linewidth}
\setlength{\LTpre}{0.7em}
\setlength{\LTpost}{0.7em}
\renewcommand{\arraystretch}{1.12}

\begin{longtable}{@{}
		R{.17\linewidth}
		R{.16\linewidth}
		R{.35\linewidth}
		R{.25\linewidth}
		@{}}
	
	\caption{\textbf{Selected quantum biosignal approaches
			and the scope of the present study.}
		The table summarises input preparation, encoding approaches
		and evaluation focus. The studies use different datasets,
		tasks and experimental settings, so their performance scores
		are not directly comparable. The present study evaluates
		representative encoders rather than reproducing the
		published end-to-end systems.}
	\label{tab:lit}\\
	
	\toprule
	Study &
	Signal and task &
	Input preparation and encoding &
	Evaluation focus\\
	\midrule
	\endfirsthead
	
	\caption[]{\textbf{Selected quantum biosignal approaches
			and the scope of the present study (continued).}}\\
	
	\toprule
	Study &
	Signal and task &
	Input preparation and encoding &
	Evaluation focus\\
	\midrule
	\endhead
	
	\bottomrule
	\endfoot
	
	\endlastfoot
	
	HQTN-SER \cite{hqtn2026}
	&
	Speech emotion recognition
	&
	Vectorised log-mel features are reduced to 32 PCA
	components. A learned affine map produces one
	$R_Y$ angle per qubit for a 3--4-qubit circuit.
	&
	Speech emotion recognition using a hybrid
	quantum tensor-network model.
	\\
	\addlinespace[3pt]
	
	QSpeech \cite{qspeech}
	&
	Speech commands and synthesis
	&
	A learned linear transformation compresses classical
	features to the input width of a variational quantum
	circuit. Circuit width varies with the application.
	&
	Speech-processing applications using low-qubit
	hybrid models.
	\\
	\addlinespace[3pt]
	
	Norval and Wang \cite{entropy2025}
	&
	Speech emotion recognition
	&
	MFCC-derived features enter an eight-qubit
	variational classifier through bounded
	$R_X$ and $R_Z$ rotations.
	&
	Speech emotion classification using
	quantum learning models.
	\\
	\addlinespace[3pt]
	
	Rajapakshe et al.\ \cite{rajapakshe2025}
	&
	Speech emotion recognition
	&
	A convolutional representation feeds angle,
	amplitude or IQP embeddings. The eight-qubit
	angle configuration uses eight scalar inputs.
	Amplitude embedding uses a normalised vector
	with $2^8$ entries.
	&
	Representation learning and speech emotion
	recognition with parameterised quantum circuits.
	\\
	\addlinespace[3pt]
	
	Ozpolat and Karabatak \cite{ozpolat2023}
	&
	ECG arrhythmia classification
	&
	PCA reduces ECG features before a ZZ feature map.
	The circuit width depends on the retained
	PCA dimension.
	&
	Arrhythmia classification using quantum-based
	machine-learning algorithms.
	\\
	\addlinespace[3pt]
	
	HTQK \cite{htqk2026}
	&
	ECG and PPG, pre-hypotension
	&
	Four physiological measurements enter $R_Y$
	rotations on four qubits. Their temporal changes
	enter $R_Z$ rotations on the same wires, with
	a CX bridge between uploads.
	&
	Pre-hypotension prediction using a
	transition-aware quantum kernel,
	including hardware validation.
	\\
	\addlinespace[3pt]
	
	DuoQ-EpiNet \cite{duoq2026}
	&
	EEG seizure detection
	&
	A wavelet scalogram is processed in
	$2\times2$ patches by a four-qubit quantum filter.
	The patch-wise construction differs from the
	whole-descriptor encoders evaluated here.
	&
	Seizure detection using a hybrid
	quantum--classical convolutional model.
	\\
	
	\midrule
	
	\rowcolor{blue!5}
	\textbf{This study}
	&
	Voice, ECG, PPG and EEG.
	Synthetic parameter recovery and clinical prediction.
	&
	Physiological descriptors are grouped into four
	registers per modality. Five representative encoders
	are evaluated at nominal budgets of 4--16 qubits,
	alongside raw descriptors and classical reference
	models. Active circuit widths vary by encoder.
	&
	Recovery of 33 known generator parameters.
	Controls examine rotation range, qubit allocation
	and readout choice. Separate clinical analyses
	report prediction changes with paired intervals.
	\\
	
	\bottomrule
\end{longtable}
\endgroup

%% file: tables/synthetic.tex
\begingroup
\footnotesize
\setlength{\tabcolsep}{1.7pt}
\setlength{\LTcapwidth}{\linewidth}
\renewcommand{\arraystretch}{1.10}
\begin{longtable}{@{}R{.20\linewidth}R{.10\linewidth}*{7}{>{\centering\arraybackslash}p{.090\linewidth}}@{}}
\caption{\textbf{Synthetic physiological read-back at the nominal 12-qubit budget.} Held-out $R^2$ with 95\% bootstrap intervals. Summary rows average within-target changes from raw descriptors. Amplitude and index/value can use fewer active qubits.}\label{tab:heat_synth}\\
\toprule
Target & Metric & Raw & Product & \makecell{Register-\\local CZ} & \makecell{Classical\\control} & \makecell{Index/\\value} & \makecell{Ampli-\\tude} & \makecell{Angle-\\PCA}\\
\midrule
\endfirsthead
\caption[]{\textbf{Synthetic physiological read-back at the nominal 12-qubit budget (continued).}}\\
\toprule
Target & Metric & Raw & Product & \makecell{Register-\\local CZ} & \makecell{Classical\\control} & \makecell{Index/\\value} & \makecell{Ampli-\\tude} & \makecell{Angle-\\PCA}\\
\midrule
\endhead
\bottomrule
\endfoot
\multicolumn{9}{@{}l}{\textbf{Voice (1,500 items)}}\\*
open quotient OQ & $R^2$ & \cellcolor[HTML]{4095C5}\textcolor{white}{\makecell{\textbf{0.76}\\[-1pt]{\fontsize{6.5}{7.2}\selectfont(0.72, 0.78)}}} & \cellcolor[HTML]{58A3CD}\textcolor{white}{\makecell{0.69\\[-1pt]{\fontsize{6.5}{7.2}\selectfont(0.65, 0.72)}}} & \cellcolor[HTML]{58A3CD}\textcolor{white}{\makecell{0.69\\[-1pt]{\fontsize{6.5}{7.2}\selectfont(0.66, 0.72)}}} & \cellcolor[HTML]{4699C7}\textcolor{white}{\makecell{0.74\\[-1pt]{\fontsize{6.5}{7.2}\selectfont(0.71, 0.77)}}} & \cellcolor[HTML]{A5CDE4}\makecell{0.48\\[-1pt]{\fontsize{6.5}{7.2}\selectfont(0.44, 0.51)}} & \cellcolor[HTML]{FFFFFF}\makecell{0.23\\[-1pt]{\fontsize{6.5}{7.2}\selectfont(0.19, 0.27)}} & \cellcolor[HTML]{F1F7FB}\makecell{0.26\\[-1pt]{\fontsize{6.5}{7.2}\selectfont(0.22, 0.31)}}\\
speed quotient SQ & $R^2$ & \cellcolor[HTML]{4095C5}\textcolor{white}{\makecell{\textbf{0.73}\\[-1pt]{\fontsize{6.5}{7.2}\selectfont(0.71, 0.76)}}} & \cellcolor[HTML]{98C6E0}\makecell{0.50\\[-1pt]{\fontsize{6.5}{7.2}\selectfont(0.46, 0.53)}} & \cellcolor[HTML]{96C5DF}\makecell{0.50\\[-1pt]{\fontsize{6.5}{7.2}\selectfont(0.46, 0.53)}} & \cellcolor[HTML]{4C9CC9}\textcolor{white}{\makecell{0.70\\[-1pt]{\fontsize{6.5}{7.2}\selectfont(0.67, 0.72)}}} & \cellcolor[HTML]{A7CEE4}\makecell{0.45\\[-1pt]{\fontsize{6.5}{7.2}\selectfont(0.42, 0.49)}} & \cellcolor[HTML]{CDE3F0}\makecell{0.35\\[-1pt]{\fontsize{6.5}{7.2}\selectfont(0.31, 0.39)}} & \cellcolor[HTML]{FFFFFF}\makecell{0.21\\[-1pt]{\fontsize{6.5}{7.2}\selectfont(0.17, 0.26)}}\\
\end{longtable}
\endgroup

%% file: tables/sweep_summary.tex
\begin{table}[!htbp]
\centering\small\setlength{\tabcolsep}{3pt}
\caption{\textbf{Rotation-range controls in the sweep implementation.} Mean held-out $R^2$ across the benchmark targets. Rotation scale multiplies $[-\pi,\pi]$. Clipping uses $\pm1.5$ SD and smooth compression uses $1.5\tanh(z/1.5)$. The implementation differs from the benchmark allocation experiment.}\label{tab:sweep}
\begin{tabularx}{\linewidth}{@{}Ycccc@{}}
\toprule
Rotation scale or control & Voice & ECG & PPG & EEG\\
\midrule
0.25 & 0.665 & 0.738 & 0.679 & 0.612\\
0.375 & 0.647 & 0.722 & 0.684 & 0.615\\
0.5 & 0.621 & 0.705 & 0.682 & 0.621\\
0.75 & 0.531 & 0.669 & 0.646 & 0.624\\
1.0 & 0.461 & 0.610 & 0.562 & 0.612\\
Full range after clipping & 0.494 & 0.639 & 0.590 & 0.625\\
Full range after smooth compression & 0.536 & 0.683 & 0.653 & 0.637\\
Classical sine--cosine, full range & 0.638 & 0.653 & 0.651 & 0.637\\
Classical sine--cosine, half range & 0.708 & 0.743 & 0.711 & 0.652\\
\bottomrule
\end{tabularx}
\end{table}

%% file: tables/benchmark_allocation.tex
\begin{table}[!htbp]
\centering\footnotesize\setlength{\tabcolsep}{3pt}
\caption{\textbf{Voice recovery after reallocating 12 benchmark qubits.} Held-out $R^2$ for $(3,3,3,3)$ and $(2,5,2,3)$ qubits across source, tract, perturbation and nonlinear registers at half range, with the paired change. Brackets give pointwise 95\% paired item-bootstrap intervals for 1,500 items per test set. The second test set was generated separately and had been examined in earlier follow-up analyses (Section~\ref{sec:prereg}).}\label{tab:benchmark-allocation}
\begin{tabularx}{\linewidth}{@{}Ycccccc@{}}
\toprule
 & \multicolumn{3}{c}{Original test set} & \multicolumn{3}{c}{Second test set}\\
\cmidrule(lr){2-4}\cmidrule(l){5-7}
Target & $(3,3,3,3)$ & $(2,5,2,3)$ & Change & $(3,3,3,3)$ & $(2,5,2,3)$ & Change\\
\midrule
First formant F1 & 0.847 & 0.917 & \makecell{+0.069\\{[0.053,0.084]}} & 0.847 & 0.914 & \makecell{+0.067\\{[0.053,0.082]}}\\
Third formant F3 & 0.832 & 0.986 & \makecell{+0.154\\{[0.138,0.173]}} & 0.852 & 0.990 & \makecell{+0.138\\{[0.122,0.155]}}\\
Open quotient & 0.733 & 0.708 & \makecell{-0.025\\{[-0.045,-0.005]}} & 0.680 & 0.662 & \makecell{-0.018\\{[-0.037,0.001]}}\\
Speed quotient & 0.673 & 0.552 & \makecell{-0.121\\{[-0.148,-0.092]}} & 0.675 & 0.528 & \makecell{-0.148\\{[-0.181,-0.118]}}\\
Return phase & 0.303 & 0.219 & \makecell{-0.084\\{[-0.121,-0.049]}} & 0.292 & 0.234 & \makecell{-0.058\\{[-0.092,-0.024]}}\\
\midrule
Mean & 0.678 & 0.676 & & 0.669 & 0.665 & \\
\bottomrule
\end{tabularx}
\end{table}

%% file: tables/budget.tex
\begingroup
\footnotesize
\setlength{\tabcolsep}{1.7pt}
\setlength{\LTcapwidth}{\linewidth}
\renewcommand{\arraystretch}{1.10}
\begin{longtable}{@{}R{.20\linewidth}R{.10\linewidth}*{7}{>{\centering\arraybackslash}p{.090\linewidth}}@{}}
\caption{\textbf{Physiological read-back across product-encoder qubit budgets.} Held-out $R^2$ with 95\% bootstrap intervals where shown. Summary rows average within-target changes from raw descriptors. The four-qubit voice run was exploratory.}\label{tab:budget}\\
\toprule
Target & Metric & Raw & 4 q & 8 q & 12 q & 16 q & \makecell{Angle-\\PCA\\(12 q)} & \makecell{Classical\\control}\\
\midrule
\endfirsthead
\caption[]{\textbf{Physiological read-back across product-encoder qubit budgets (continued).}}\\
\toprule
Target & Metric & Raw & 4 q & 8 q & 12 q & 16 q & \makecell{Angle-\\PCA\\(12 q)} & \makecell{Classical\\control}\\
\midrule
\endhead
\bottomrule
\endfoot
\multicolumn{9}{@{}l}{\textbf{Voice (1,500 items)}}\\*
open quotient OQ & $R^2$ & \cellcolor[HTML]{4095C5}\textcolor{white}{\makecell{\textbf{0.76}}} & \cellcolor[HTML]{FFFFFF}\makecell{0.13\\[-1pt]{\fontsize{6.5}{7.2}\selectfont(0.10, 0.17)}} & \cellcolor[HTML]{77B4D6}\makecell{0.58\\[-1pt]{\fontsize{6.5}{7.2}\selectfont(0.54, 0.61)}} & \cellcolor[HTML]{55A1CC}\textcolor{white}{\makecell{0.69\\[-1pt]{\fontsize{6.5}{7.2}\selectfont(0.65, 0.72)}}} & \cellcolor[HTML]{54A1CB}\textcolor{white}{\makecell{0.69\\[-1pt]{\fontsize{6.5}{7.2}\selectfont(0.65, 0.72)}}} & \cellcolor[HTML]{D7E9F3}\makecell{0.26\\[-1pt]{\fontsize{6.5}{7.2}\selectfont(0.22, 0.31)}} & \cellcolor[HTML]{4598C7}\textcolor{white}{\makecell{0.74\\[-1pt]{\fontsize{6.5}{7.2}\selectfont(0.71, 0.77)}}}\\
speed quotient SQ & $R^2$ & \cellcolor[HTML]{4095C5}\textcolor{white}{\makecell{\textbf{0.73}}} & \cellcolor[HTML]{FFFFFF}\makecell{0.10\\[-1pt]{\fontsize{6.5}{7.2}\selectfont(0.07, 0.14)}} & \cellcolor[HTML]{9EC9E2}\makecell{0.42\\[-1pt]{\fontsize{6.5}{7.2}\selectfont(0.38, 0.47)}} & \cellcolor[HTML]{88BDDB}\makecell{0.50\\[-1pt]{\fontsize{6.5}{7.2}\selectfont(0.46, 0.53)}} & \cellcolor[HTML]{5CA5CE}\textcolor{white}{\makecell{0.64\\[-1pt]{\fontsize{6.5}{7.2}\selectfont(0.61, 0.67)}}} & \cellcolor[HTML]{DDECF5}\makecell{0.21\\[-1pt]{\fontsize{6.5}{7.2}\selectfont(0.17, 0.26)}} & \cellcolor[HTML]{4A9BC8}\textcolor{white}{\makecell{0.70\\[-1pt]{\fontsize{6.5}{7.2}\selectfont(0.67, 0.72)}}}\\
\end{longtable}
\endgroup

%% file: tables/clinical_paired.tex
\begin{table}[!htbp]
\centering\footnotesize\setlength{\tabcolsep}{4pt}\renewcommand{\arraystretch}{1.15}
\caption{\textbf{Clinical prediction changes from physiological inputs.} Preprocessing was fitted within training folds. Each encoded cell gives the absolute score, paired change from raw and its 95\% participant-bootstrap interval. Raw scores are repeated in both panels for reference. The nominal budget is 12 qubits.}\label{tab:clin_paired}
\begin{tabularx}{\linewidth}{@{}Yccccc@{}}
\toprule
\multicolumn{6}{@{}l}{\textbf{Panel A. Product and angle-PCA}}\\
Task & Metric & Raw & Product & \makecell{Product\\half range} & Angle-PCA\\
\midrule
T1 breathiness (PVQD) & $R^2$ & 0.444 & \makecell{0.326\\[-1pt]{\scriptsize -0.1178}\\{\scriptsize [-0.1527,-0.0809]}} & \makecell{0.395\\[-1pt]{\scriptsize -0.0490}\\{\scriptsize [-0.0805,-0.0181]}} & \makecell{0.091\\[-1pt]{\scriptsize -0.3529}\\{\scriptsize [-0.4162,-0.2915]}}\\
T2 abnormal vs normal (PTB-XL) & AUROC & 0.861 & \makecell{0.865\\[-1pt]{\scriptsize +0.0041}\\{\scriptsize [-0.0005,+0.0088]}} & \makecell{0.869\\[-1pt]{\scriptsize +0.0075}\\{\scriptsize [+0.0040,+0.0110]}} & \makecell{0.812\\[-1pt]{\scriptsize -0.0489}\\{\scriptsize [-0.0578,-0.0408]}}\\
T4 age (Hb-PPG) & $R^2$ & 0.590 & \makecell{0.432\\[-1pt]{\scriptsize -0.1582}\\{\scriptsize [-0.2402,-0.0854]}} & \makecell{0.526\\[-1pt]{\scriptsize -0.0643}\\{\scriptsize [-0.1268,-0.0075]}} & \makecell{0.087\\[-1pt]{\scriptsize -0.5029}\\{\scriptsize [-0.6241,-0.3956]}}\\
T6 sleep stage (Sleep-EDF) & \makecell{Macro\\AUROC} & 0.901 & \makecell{0.894\\[-1pt]{\scriptsize -0.0071}\\{\scriptsize [-0.0107,-0.0032]}} & \makecell{0.899\\[-1pt]{\scriptsize -0.0020}\\{\scriptsize [-0.0043,+0.0009]}} & \makecell{0.844\\[-1pt]{\scriptsize -0.0574}\\{\scriptsize [-0.0665,-0.0492]}}\\
\bottomrule
\end{tabularx}
\par\medskip
\begin{tabularx}{\linewidth}{@{}Yccccc@{}}
\toprule
\multicolumn{6}{@{}l}{\textbf{Panel B. Additional comparisons}}\\
Task & Metric & Raw & \makecell{Classical\\matched output} & Index/value & Amplitude\\
\midrule
T1 breathiness (PVQD) & $R^2$ & 0.444 & \makecell{0.441\\[-1pt]{\scriptsize -0.0037}\\{\scriptsize [-0.0223,+0.0128]}} & \makecell{0.290\\[-1pt]{\scriptsize -0.1544}\\{\scriptsize [-0.2068,-0.0987]}} & \makecell{0.229\\[-1pt]{\scriptsize -0.2152}\\{\scriptsize [-0.2731,-0.1618]}}\\
T2 abnormal vs normal (PTB-XL) & AUROC & 0.861 & \makecell{0.858\\[-1pt]{\scriptsize -0.0030}\\{\scriptsize [-0.0059,-0.0002]}} & \makecell{0.807\\[-1pt]{\scriptsize -0.0546}\\{\scriptsize [-0.0641,-0.0452]}} & \makecell{0.770\\[-1pt]{\scriptsize -0.0911}\\{\scriptsize [-0.1021,-0.0806]}}\\
T4 age (Hb-PPG) & $R^2$ & 0.590 & \makecell{0.555\\[-1pt]{\scriptsize -0.0350}\\{\scriptsize [-0.0665,-0.0043]}} & \makecell{0.484\\[-1pt]{\scriptsize -0.1061}\\{\scriptsize [-0.1802,-0.0301]}} & \makecell{0.288\\[-1pt]{\scriptsize -0.3016}\\{\scriptsize [-0.3937,-0.2112]}}\\
T6 sleep stage (Sleep-EDF) & \makecell{Macro\\AUROC} & 0.901 & \makecell{0.903\\[-1pt]{\scriptsize +0.0019}\\{\scriptsize [-0.0011,+0.0059]}} & \makecell{0.879\\[-1pt]{\scriptsize -0.0222}\\{\scriptsize [-0.0271,-0.0171]}} & \makecell{0.869\\[-1pt]{\scriptsize -0.0325}\\{\scriptsize [-0.0363,-0.0288]}}\\
\bottomrule
\end{tabularx}
\end{table}

%% file: tables/clinical.tex
\begingroup
\footnotesize
\setlength{\tabcolsep}{1.7pt}
\setlength{\LTcapwidth}{\linewidth}
\renewcommand{\arraystretch}{1.10}
\begin{longtable}{@{}R{.176\linewidth}R{.082\linewidth}*{7}{>{\centering\arraybackslash}p{.096\linewidth}}@{}}
	\caption{\textbf{Clinical prediction scores on participant-disjoint evaluations.} Encoded cells show the absolute score, the change from the corresponding raw score and its 95\% paired participant-bootstrap interval. Raw cells show the absolute score and its 95\% interval. Interval endpoints are stacked within each cell. Product variants use a nominal 12-qubit budget.}\label{tab:clin}\\
	\toprule
	Task and input & Metric & Raw & Product & \makecell{Product\\half-\\range} & \makecell{Angle-\\PCA} & \makecell{Classical\\control} & \makecell{Index/\\value} & \makecell{Ampli-\\tude}\\
	\midrule
	\endfirsthead
	\caption[]{\textbf{Clinical prediction scores on participant-disjoint evaluations (continued).}}\\
	\toprule
	Task and input & Metric & Raw & Product & \makecell{Product\\half-\\range} & \makecell{Angle-\\PCA} & \makecell{Classical\\control} & \makecell{Index/\\value} & \makecell{Ampli-\\tude}\\
	\midrule
	\endhead
	\bottomrule
	\endfoot
	\multicolumn{9}{@{}l}{\textbf{Voice (PVQD)}}\\*
Breathiness $\cdot$ physiological & $R^2$ & \makecell{0.444\\{\fontsize{7}{8}\selectfont \shortstack{[0.359,\\0.517]}}} & \makecell{0.326\\{\fontsize{7}{8}\selectfont -0.118}\\{\fontsize{7}{8}\selectfont \shortstack{[-0.153,\\-0.081]}}} & \makecell{0.395\\{\fontsize{7}{8}\selectfont -0.049}\\{\fontsize{7}{8}\selectfont \shortstack{[-0.080,\\-0.018]}}} & \makecell{0.091\\{\fontsize{7}{8}\selectfont -0.353}\\{\fontsize{7}{8}\selectfont \shortstack{[-0.416,\\-0.291]}}} & \makecell{0.441\\{\fontsize{7}{8}\selectfont -0.004}\\{\fontsize{7}{8}\selectfont \shortstack{[-0.022,\\0.013]}}} & \makecell{0.290\\{\fontsize{7}{8}\selectfont -0.154}\\{\fontsize{7}{8}\selectfont \shortstack{[-0.207,\\-0.099]}}} & \makecell{0.229\\{\fontsize{7}{8}\selectfont -0.215}\\{\fontsize{7}{8}\selectfont \shortstack{[-0.273,\\-0.162]}}}\\
Breathiness $\cdot$ MFCC & $R^2$ & \makecell{0.347\\{\fontsize{7}{8}\selectfont \shortstack{[0.262,\\0.414]}}} & \makecell{0.261\\{\fontsize{7}{8}\selectfont -0.086}\\{\fontsize{7}{8}\selectfont \shortstack{[-0.127,\\-0.041]}}} & \makecell{0.334\\{\fontsize{7}{8}\selectfont -0.014}\\{\fontsize{7}{8}\selectfont \shortstack{[-0.048,\\0.026]}}} & \makecell{0.189\\{\fontsize{7}{8}\selectfont -0.158}\\{\fontsize{7}{8}\selectfont \shortstack{[-0.210,\\-0.107]}}} & \makecell{0.343\\{\fontsize{7}{8}\selectfont -0.004}\\{\fontsize{7}{8}\selectfont \shortstack{[-0.025,\\0.022]}}} & \makecell{0.226\\{\fontsize{7}{8}\selectfont -0.121}\\{\fontsize{7}{8}\selectfont \shortstack{[-0.169,\\-0.071]}}} & \makecell{0.146\\{\fontsize{7}{8}\selectfont -0.201}\\{\fontsize{7}{8}\selectfont \shortstack{[-0.255,\\-0.140]}}}\\
Breathiness $\cdot$ log-mel & $R^2$ & \makecell{0.200\\{\fontsize{7}{8}\selectfont \shortstack{[0.114,\\0.271]}}} & \makecell{0.117\\{\fontsize{7}{8}\selectfont -0.082}\\{\fontsize{7}{8}\selectfont \shortstack{[-0.149,\\-0.017]}}} & \makecell{0.175\\{\fontsize{7}{8}\selectfont -0.024}\\{\fontsize{7}{8}\selectfont \shortstack{[-0.092,\\0.048]}}} & \makecell{0.171\\{\fontsize{7}{8}\selectfont -0.029}\\{\fontsize{7}{8}\selectfont \shortstack{[-0.108,\\0.045]}}} & \makecell{0.212\\{\fontsize{7}{8}\selectfont +0.012}\\{\fontsize{7}{8}\selectfont \shortstack{[-0.005,\\0.034]}}} & \makecell{0.181\\{\fontsize{7}{8}\selectfont -0.018}\\{\fontsize{7}{8}\selectfont \shortstack{[-0.075,\\0.036]}}} & \makecell{0.069\\{\fontsize{7}{8}\selectfont -0.131}\\{\fontsize{7}{8}\selectfont \shortstack{[-0.190,\\-0.070]}}}\\
\addlinespace[4pt]
\multicolumn{9}{@{}l}{\textbf{ECG (PTB-XL)}}\\*
Abnormal vs normal $\cdot$ physiological & AUROC & \makecell{0.861\\{\fontsize{7}{8}\selectfont \shortstack{[0.849,\\0.873]}}} & \makecell{0.865\\{\fontsize{7}{8}\selectfont +0.0041}\\{\fontsize{7}{8}\selectfont \shortstack{[-0.0005,\\0.0088]}}} & \makecell{0.869\\{\fontsize{7}{8}\selectfont +0.0075}\\{\fontsize{7}{8}\selectfont \shortstack{[0.0040,\\0.0110]}}} & \makecell{0.812\\{\fontsize{7}{8}\selectfont -0.0489}\\{\fontsize{7}{8}\selectfont \shortstack{[-0.0578,\\-0.0408]}}} & \makecell{0.858\\{\fontsize{7}{8}\selectfont -0.0030}\\{\fontsize{7}{8}\selectfont \shortstack{[-0.0059,\\-0.0002]}}} & \makecell{0.807\\{\fontsize{7}{8}\selectfont -0.0546}\\{\fontsize{7}{8}\selectfont \shortstack{[-0.0641,\\-0.0452]}}} & \makecell{0.770\\{\fontsize{7}{8}\selectfont -0.0911}\\{\fontsize{7}{8}\selectfont \shortstack{[-0.1021,\\-0.0806]}}}\\
Abnormal vs normal $\cdot$ median beat & AUROC & \makecell{0.875\\{\fontsize{7}{8}\selectfont \shortstack{[0.865,\\0.885]}}} & \makecell{0.833\\{\fontsize{7}{8}\selectfont -0.0423}\\{\fontsize{7}{8}\selectfont \shortstack{[-0.0506,\\-0.0341]}}} & \makecell{0.862\\{\fontsize{7}{8}\selectfont -0.0129}\\{\fontsize{7}{8}\selectfont \shortstack{[-0.0181,\\-0.0074]}}} & \makecell{0.801\\{\fontsize{7}{8}\selectfont -0.0747}\\{\fontsize{7}{8}\selectfont \shortstack{[-0.0865,\\-0.0627]}}} & \makecell{0.871\\{\fontsize{7}{8}\selectfont -0.0046}\\{\fontsize{7}{8}\selectfont \shortstack{[-0.0091,\\0.0002]}}} & \makecell{0.868\\{\fontsize{7}{8}\selectfont -0.0072}\\{\fontsize{7}{8}\selectfont \shortstack{[-0.0119,\\-0.0025]}}} & \makecell{0.812\\{\fontsize{7}{8}\selectfont -0.0631}\\{\fontsize{7}{8}\selectfont \shortstack{[-0.0735,\\-0.0535]}}}\\
Abnormal vs normal $\cdot$ band power & AUROC & \makecell{0.767\\{\fontsize{7}{8}\selectfont \shortstack{[0.752,\\0.781]}}} & \makecell{0.761\\{\fontsize{7}{8}\selectfont -0.0061}\\{\fontsize{7}{8}\selectfont \shortstack{[-0.0136,\\0.0016]}}} & \makecell{0.768\\{\fontsize{7}{8}\selectfont +0.0013}\\{\fontsize{7}{8}\selectfont \shortstack{[-0.0047,\\0.0077]}}} & \makecell{0.753\\{\fontsize{7}{8}\selectfont -0.0139}\\{\fontsize{7}{8}\selectfont \shortstack{[-0.0258,\\-0.0022]}}} & \makecell{0.773\\{\fontsize{7}{8}\selectfont +0.0064}\\{\fontsize{7}{8}\selectfont \shortstack{[0.0020,\\0.0106]}}} & \makecell{0.752\\{\fontsize{7}{8}\selectfont -0.0150}\\{\fontsize{7}{8}\selectfont \shortstack{[-0.0250,\\-0.0051]}}} & \makecell{0.660\\{\fontsize{7}{8}\selectfont -0.1069}\\{\fontsize{7}{8}\selectfont \shortstack{[-0.1230,\\-0.0914]}}}\\
Age $\cdot$ physiological & $R^2$ & \makecell{0.133\\{\fontsize{7}{8}\selectfont \shortstack{[0.109,\\0.160]}}} & \makecell{0.159\\{\fontsize{7}{8}\selectfont +0.0253}\\{\fontsize{7}{8}\selectfont \shortstack{[0.0020,\\0.0492]}}} & \makecell{0.162\\{\fontsize{7}{8}\selectfont +0.0286}\\{\fontsize{7}{8}\selectfont \shortstack{[0.0103,\\0.0491]}}} & \makecell{0.103\\{\fontsize{7}{8}\selectfont -0.0300}\\{\fontsize{7}{8}\selectfont \shortstack{[-0.0520,\\-0.0065]}}} & \makecell{0.152\\{\fontsize{7}{8}\selectfont +0.0186}\\{\fontsize{7}{8}\selectfont \shortstack{[0.0048,\\0.0341]}}} & \makecell{0.119\\{\fontsize{7}{8}\selectfont -0.0148}\\{\fontsize{7}{8}\selectfont \shortstack{[-0.0364,\\0.0084]}}} & \makecell{0.082\\{\fontsize{7}{8}\selectfont -0.0516}\\{\fontsize{7}{8}\selectfont \shortstack{[-0.0754,\\-0.0292]}}}\\
\addlinespace[4pt]
\multicolumn{9}{@{}l}{\textbf{PPG (Hb-PPG)}}\\*
Age $\cdot$ physiological & $R^2$ & \makecell{0.590\\{\fontsize{7}{8}\selectfont \shortstack{[0.513,\\0.660]}}} & \makecell{0.432\\{\fontsize{7}{8}\selectfont -0.158}\\{\fontsize{7}{8}\selectfont \shortstack{[-0.240,\\-0.085]}}} & \makecell{0.526\\{\fontsize{7}{8}\selectfont -0.064}\\{\fontsize{7}{8}\selectfont \shortstack{[-0.127,\\-0.007]}}} & \makecell{0.087\\{\fontsize{7}{8}\selectfont -0.503}\\{\fontsize{7}{8}\selectfont \shortstack{[-0.624,\\-0.396]}}} & \makecell{0.555\\{\fontsize{7}{8}\selectfont -0.035}\\{\fontsize{7}{8}\selectfont \shortstack{[-0.066,\\-0.004]}}} & \makecell{0.484\\{\fontsize{7}{8}\selectfont -0.106}\\{\fontsize{7}{8}\selectfont \shortstack{[-0.180,\\-0.030]}}} & \makecell{0.288\\{\fontsize{7}{8}\selectfont -0.302}\\{\fontsize{7}{8}\selectfont \shortstack{[-0.394,\\-0.211]}}}\\
Age $\cdot$ median pulse & $R^2$ & \makecell{0.591\\{\fontsize{7}{8}\selectfont \shortstack{[0.518,\\0.659]}}} & \makecell{0.380\\{\fontsize{7}{8}\selectfont -0.211}\\{\fontsize{7}{8}\selectfont \shortstack{[-0.312,\\-0.117]}}} & \makecell{0.462\\{\fontsize{7}{8}\selectfont -0.130}\\{\fontsize{7}{8}\selectfont \shortstack{[-0.199,\\-0.064]}}} & \makecell{0.348\\{\fontsize{7}{8}\selectfont -0.243}\\{\fontsize{7}{8}\selectfont \shortstack{[-0.363,\\-0.132]}}} & \makecell{0.588\\{\fontsize{7}{8}\selectfont -0.003}\\{\fontsize{7}{8}\selectfont \shortstack{[-0.023,\\0.016]}}} & \makecell{0.520\\{\fontsize{7}{8}\selectfont -0.071}\\{\fontsize{7}{8}\selectfont \shortstack{[-0.118,\\-0.027]}}} & \makecell{0.458\\{\fontsize{7}{8}\selectfont -0.133}\\{\fontsize{7}{8}\selectfont \shortstack{[-0.208,\\-0.064]}}}\\
Age $\cdot$ band power & $R^2$ & \makecell{0.561\\{\fontsize{7}{8}\selectfont \shortstack{[0.492,\\0.626]}}} & \makecell{0.478\\{\fontsize{7}{8}\selectfont -0.083}\\{\fontsize{7}{8}\selectfont \shortstack{[-0.155,\\-0.018]}}} & \makecell{0.559\\{\fontsize{7}{8}\selectfont -0.002}\\{\fontsize{7}{8}\selectfont \shortstack{[-0.057,\\0.048]}}} & \makecell{0.118\\{\fontsize{7}{8}\selectfont -0.444}\\{\fontsize{7}{8}\selectfont \shortstack{[-0.580,\\-0.318]}}} & \makecell{0.543\\{\fontsize{7}{8}\selectfont -0.018}\\{\fontsize{7}{8}\selectfont \shortstack{[-0.042,\\0.009]}}} & \makecell{0.562\\{\fontsize{7}{8}\selectfont +0.000}\\{\fontsize{7}{8}\selectfont \shortstack{[-0.060,\\0.059]}}} & \makecell{0.152\\{\fontsize{7}{8}\selectfont -0.409}\\{\fontsize{7}{8}\selectfont \shortstack{[-0.531,\\-0.293]}}}\\
Diastolic BP $\cdot$ physiological & $R^2$ & \makecell{0.153\\{\fontsize{7}{8}\selectfont \shortstack{[0.016,\\0.281]}}} & \makecell{0.032\\{\fontsize{7}{8}\selectfont -0.122}\\{\fontsize{7}{8}\selectfont \shortstack{[-0.249,\\0.005]}}} & \makecell{0.111\\{\fontsize{7}{8}\selectfont -0.042}\\{\fontsize{7}{8}\selectfont \shortstack{[-0.150,\\0.064]}}} & \makecell{-0.260\\{\fontsize{7}{8}\selectfont -0.413}\\{\fontsize{7}{8}\selectfont \shortstack{[-0.616,\\-0.209]}}} & \makecell{0.095\\{\fontsize{7}{8}\selectfont -0.058}\\{\fontsize{7}{8}\selectfont \shortstack{[-0.133,\\0.017]}}} & \makecell{0.112\\{\fontsize{7}{8}\selectfont -0.042}\\{\fontsize{7}{8}\selectfont \shortstack{[-0.146,\\0.065]}}} & \makecell{-0.022\\{\fontsize{7}{8}\selectfont -0.175}\\{\fontsize{7}{8}\selectfont \shortstack{[-0.324,\\-0.034]}}}\\
\addlinespace[4pt]
\multicolumn{9}{@{}l}{\textbf{EEG (Sleep-EDF)}}\\*
Sleep stage $\cdot$ physiological & \makecell{Macro\\AUROC} & \makecell{0.901\\{\fontsize{7}{8}\selectfont \shortstack{[0.886,\\0.914]}}} & \makecell{0.894\\{\fontsize{7}{8}\selectfont -0.007}\\{\fontsize{7}{8}\selectfont \shortstack{[-0.011,\\-0.003]}}} & \makecell{0.899\\{\fontsize{7}{8}\selectfont -0.002}\\{\fontsize{7}{8}\selectfont \shortstack{[-0.004,\\0.001]}}} & \makecell{0.844\\{\fontsize{7}{8}\selectfont -0.057}\\{\fontsize{7}{8}\selectfont \shortstack{[-0.067,\\-0.049]}}} & \makecell{0.903\\{\fontsize{7}{8}\selectfont +0.002}\\{\fontsize{7}{8}\selectfont \shortstack{[-0.001,\\0.006]}}} & \makecell{0.879\\{\fontsize{7}{8}\selectfont -0.022}\\{\fontsize{7}{8}\selectfont \shortstack{[-0.027,\\-0.017]}}} & \makecell{0.869\\{\fontsize{7}{8}\selectfont -0.033}\\{\fontsize{7}{8}\selectfont \shortstack{[-0.036,\\-0.029]}}}\\
Sleep stage $\cdot$ band power & \makecell{Macro\\AUROC} & \makecell{0.898\\{\fontsize{7}{8}\selectfont \shortstack{[0.884,\\0.912]}}} & \makecell{0.890\\{\fontsize{7}{8}\selectfont -0.008}\\{\fontsize{7}{8}\selectfont \shortstack{[-0.011,\\-0.005]}}} & \makecell{0.890\\{\fontsize{7}{8}\selectfont -0.008}\\{\fontsize{7}{8}\selectfont \shortstack{[-0.011,\\-0.005]}}} & \makecell{0.815\\{\fontsize{7}{8}\selectfont -0.083}\\{\fontsize{7}{8}\selectfont \shortstack{[-0.095,\\-0.072]}}} & \makecell{0.898\\{\fontsize{7}{8}\selectfont +0.000}\\{\fontsize{7}{8}\selectfont \shortstack{[-0.002,\\0.004]}}} & \makecell{0.879\\{\fontsize{7}{8}\selectfont -0.019}\\{\fontsize{7}{8}\selectfont \shortstack{[-0.025,\\-0.014]}}} & \makecell{0.788\\{\fontsize{7}{8}\selectfont -0.110}\\{\fontsize{7}{8}\selectfont \shortstack{[-0.125,\\-0.097]}}}\\
Sleep stage $\cdot$ raw epoch & \makecell{Macro\\AUROC} & \makecell{0.683\\{\fontsize{7}{8}\selectfont \shortstack{[0.667,\\0.697]}}} & \makecell{0.590\\{\fontsize{7}{8}\selectfont -0.093}\\{\fontsize{7}{8}\selectfont \shortstack{[-0.104,\\-0.081]}}} & \makecell{0.619\\{\fontsize{7}{8}\selectfont -0.064}\\{\fontsize{7}{8}\selectfont \shortstack{[-0.074,\\-0.054]}}} & \makecell{0.591\\{\fontsize{7}{8}\selectfont -0.092}\\{\fontsize{7}{8}\selectfont \shortstack{[-0.100,\\-0.082]}}} & \makecell{0.660\\{\fontsize{7}{8}\selectfont -0.023}\\{\fontsize{7}{8}\selectfont \shortstack{[-0.027,\\-0.018]}}} & \makecell{0.736\\{\fontsize{7}{8}\selectfont +0.053}\\{\fontsize{7}{8}\selectfont \shortstack{[0.043,\\0.062]}}} & \makecell{0.671\\{\fontsize{7}{8}\selectfont -0.012}\\{\fontsize{7}{8}\selectfont \shortstack{[-0.021,\\-0.001]}}}\\
\end{longtable}
\endgroup

%% file: tables/folding_targets.tex
\begin{longtable}{llrrrrrr}
\caption{\textbf{Per-target rotation-range controls.} Held-out product-encoder $R^2$ at the nominal 12-qubit budget (sweep implementation, one run per modality) at full range, half range, full range after clipping at $\pm1.5$ SD, and full range after $1.5\tanh(z/1.5)$; changes are paired differences from full range with 95\% item-bootstrap intervals. $^*$PPG targets outside the main benchmark.}\label{tab:folding-targets}\\
\toprule Signal & Target & Full & Half & $\Delta$ half [95\% CI] & Clipped & $\Delta$ clip & tanh\\ \midrule \endfirsthead
\toprule Signal & Target & Full & Half & $\Delta$ half [95\% CI] & Clipped & $\Delta$ clip & tanh\\ \midrule \endhead
Voice & F1 & 0.605 & 0.837 & +0.232 [+0.20, +0.26] & 0.666 & +0.061 & 0.749\\
Voice & F3 & 0.560 & 0.765 & +0.204 [+0.18, +0.23] & 0.601 & +0.041 & 0.648\\
Voice & open quotient & 0.488 & 0.665 & +0.177 [+0.14, +0.21] & 0.523 & +0.035 & 0.550\\
Voice & speed quotient & 0.494 & 0.619 & +0.125 [+0.10, +0.15] & 0.535 & +0.041 & 0.573\\
Voice & return phase & 0.156 & 0.218 & +0.061 [+0.03, +0.09] & 0.145 & -0.011 & 0.159\\
\midrule
ECG & P/R amplitude & 0.873 & 0.947 & +0.074 [+0.04, +0.12] & 0.877 & +0.003 & 0.928\\
ECG & S/R amplitude & 0.474 & 0.583 & +0.109 [+0.07, +0.15] & 0.499 & +0.025 & 0.580\\
ECG & T/R amplitude & 0.955 & 0.986 & +0.030 [+0.02, +0.04] & 0.928 & -0.027 & 0.976\\
ECG & P width & 0.226 & 0.331 & +0.105 [+0.07, +0.14] & 0.270 & +0.044 & 0.303\\
ECG & QRS width & 0.558 & 0.677 & +0.118 [+0.09, +0.15] & 0.593 & +0.035 & 0.629\\
ECG & T width & 0.438 & 0.558 & +0.120 [+0.09, +0.16] & 0.490 & +0.052 & 0.519\\
ECG & heart rate & 0.946 & 0.993 & +0.047 [+0.04, +0.06] & 0.977 & +0.031 & 0.984\\
ECG & HRV & 0.722 & 0.837 & +0.114 [+0.09, +0.14] & 0.758 & +0.036 & 0.813\\
ECG & LF/HF & 0.193 & 0.274 & +0.081 [+0.04, +0.12] & 0.221 & +0.029 & 0.261\\
ECG & PR phase & 0.586 & 0.738 & +0.152 [+0.12, +0.19] & 0.644 & +0.058 & 0.719\\
ECG & QT phase & 0.734 & 0.835 & +0.100 [+0.07, +0.13] & 0.767 & +0.033 & 0.804\\
\midrule
PPG & crest time & 0.369 & 0.501 & +0.132 [+0.08, +0.18] & 0.435 & +0.066 & 0.505\\
PPG & heart rate & 0.985 & 0.995 & +0.009 [+0.01, +0.01] & 0.990 & +0.005 & 0.993\\
PPG & HRV & 0.867 & 0.962 & +0.095 [+0.07, +0.13] & 0.820 & -0.047 & 0.929\\
PPG & LF/HF & 0.467 & 0.580 & +0.113 [+0.08, +0.15] & 0.506 & +0.038 & 0.529\\
PPG & notch depth$^*$ & 0.008 & 0.017 & +0.008 [-0.01, +0.02] & 0.012 & +0.003 & 0.011\\
PPG & resp. modulation & 0.516 & 0.765 & +0.249 [+0.21, +0.29] & 0.613 & +0.097 & 0.699\\
PPG & resp. rate & 0.391 & 0.622 & +0.231 [+0.19, +0.27] & 0.448 & +0.057 & 0.623\\
PPG & reflection index & 0.282 & 0.383 & +0.101 [+0.07, +0.13] & 0.293 & +0.010 & 0.342\\
PPG & diastolic delay$^*$ & 0.078 & 0.056 & -0.022 [-0.05, +0.00] & 0.055 & -0.023 & 0.065\\
PPG & notch time & 0.505 & 0.596 & +0.091 [+0.06, +0.12] & 0.536 & +0.031 & 0.555\\
PPG & systolic width & 0.677 & 0.738 & +0.062 [+0.04, +0.09] & 0.673 & -0.003 & 0.698\\
\midrule
EEG & gain A & 0.441 & 0.436 & -0.005 [-0.02, +0.01] & 0.444 & +0.003 & 0.442\\
EEG & A/B & 0.545 & 0.526 & -0.019 [-0.04, +0.00] & 0.557 & +0.012 & 0.555\\
EEG & gain B & 0.320 & 0.280 & -0.040 [-0.07, -0.02] & 0.326 & +0.007 & 0.329\\
EEG & connectivity C & 0.744 & 0.743 & -0.001 [-0.01, +0.01] & 0.746 & +0.002 & 0.751\\
EEG & rate a & 0.838 & 0.843 & +0.005 [-0.01, +0.02] & 0.856 & +0.019 & 0.877\\
EEG & rate b & 0.784 & 0.781 & -0.003 [-0.02, +0.02] & 0.795 & +0.011 & 0.800\\
EEG & input mean & 0.556 & 0.542 & -0.014 [-0.03, +0.01] & 0.540 & -0.016 & 0.563\\
EEG & input SD & 0.673 & 0.818 & +0.145 [+0.10, +0.20] & 0.737 & +0.064 & 0.783\\
\bottomrule
\end{longtable}

%% file: tables/capacity_targets.tex
\begingroup
\footnotesize
\setlength{\tabcolsep}{3pt}
\setlength{\LTcapwidth}{\linewidth}
\begin{longtable}{@{}lR{.19\linewidth}R{.16\linewidth}rrrrr@{}}
\caption{\textbf{Per-target register capacity.} Carrier register chosen on development data, its descriptor count $d_R$ against the 12-qubit bound of six dimensions, the fraction of its standardised values beyond $\pm1.5$ SD, and raw and half-range product read-back (benchmark encoder) with the paired change. $^*$outside the main benchmark.}\label{tab:capacity-targets}\\
\toprule Signal & Target & Carrier & $d_R$ & Tail frac. & Raw & \makecell{Product\\half range} & $\Delta$ [95\% CI]\\ \midrule \endfirsthead
\toprule Signal & Target & Carrier & $d_R$ & Tail frac. & Raw & \makecell{Product\\half range} & $\Delta$ [95\% CI]\\ \midrule \endhead
Voice & F1 & R2 & 12 & 0.11 & 0.963 & 0.847 & -0.116 [-0.13, -0.10]\\
Voice & F3 & R2 & 12 & 0.11 & 0.994 & 0.832 & -0.162 [-0.18, -0.15]\\
Voice & open quotient & R1 & 7 & 0.08 & 0.785 & 0.733 & -0.052 [-0.07, -0.03]\\
Voice & speed quotient & R1 & 7 & 0.08 & 0.758 & 0.673 & -0.086 [-0.11, -0.07]\\
Voice & return phase & R2 & 12 & 0.11 & 0.488 & 0.303 & -0.185 [-0.22, -0.15]\\
\midrule
ECG & P/R amplitude & R3 amplitude & 7 & 0.07 & 0.962 & 0.953 & -0.009 [-0.02, -0.00]\\
ECG & S/R amplitude & R3 amplitude & 7 & 0.07 & 0.866 & 0.745 & -0.121 [-0.15, -0.09]\\
ECG & T/R amplitude & R3 amplitude & 7 & 0.07 & 0.989 & 0.985 & -0.004 [-0.01, -0.00]\\
ECG & P width & R2 intervals & 6 & 0.10 & 0.462 & 0.384 & -0.078 [-0.11, -0.05]\\
ECG & QRS width & R3 amplitude & 7 & 0.07 & 0.801 & 0.782 & -0.019 [-0.03, -0.00]\\
ECG & T width & R2 intervals & 6 & 0.10 & 0.670 & 0.603 & -0.066 [-0.09, -0.04]\\
ECG & heart rate & R1 rhythm & 7 & 0.11 & 1.000 & 0.997 & -0.003 [-0.00, -0.00]\\
ECG & HRV & R1 rhythm & 7 & 0.11 & 0.867 & 0.866 & -0.001 [-0.02, +0.02]\\
ECG & LF/HF & R1 rhythm & 7 & 0.11 & 0.385 & 0.367 & -0.018 [-0.03, -0.00]\\
ECG & PR phase & R2 intervals & 6 & 0.10 & 0.845 & 0.802 & -0.043 [-0.06, -0.02]\\
ECG & QT phase & R2 intervals & 6 & 0.10 & 0.914 & 0.905 & -0.009 [-0.02, +0.00]\\
\midrule
PPG & crest time & R2 timing & 5 & 0.14 & 0.557 & 0.567 & +0.010 [-0.02, +0.05]\\
PPG & heart rate & R1 rhythm & 6 & 0.10 & 0.998 & 0.997 & -0.001 [-0.00, -0.00]\\
PPG & HRV & R1 rhythm & 6 & 0.10 & 0.969 & 0.974 & +0.005 [-0.01, +0.02]\\
PPG & LF/HF & R1 rhythm & 6 & 0.10 & 0.674 & 0.655 & -0.019 [-0.04, -0.00]\\
PPG & notch depth$^*$ & R3 amplitude & 6 & 0.11 & 0.052 & 0.071 & +0.020 [-0.00, +0.04]\\
PPG & resp. modulation & R3 amplitude & 6 & 0.11 & 0.777 & 0.784 & +0.008 [-0.00, +0.02]\\
PPG & resp. rate & R3 amplitude & 6 & 0.11 & 0.952 & 0.939 & -0.013 [-0.02, -0.00]\\
PPG & reflection index & R3 amplitude & 6 & 0.11 & 0.498 & 0.486 & -0.012 [-0.03, +0.01]\\
PPG & diastolic delay$^*$ & R2 timing & 5 & 0.14 & 0.199 & 0.162 & -0.037 [-0.07, -0.01]\\
PPG & notch time & R2 timing & 5 & 0.14 & 0.636 & 0.657 & +0.020 [-0.01, +0.05]\\
PPG & systolic width & R2 timing & 5 & 0.14 & 0.817 & 0.821 & +0.004 [-0.01, +0.02]\\
\midrule
EEG & gain A & R3 hjorth & 6 & 0.09 & 0.474 & 0.458 & -0.016 [-0.03, +0.00]\\
EEG & A/B & R3 hjorth & 6 & 0.09 & 0.604 & 0.596 & -0.008 [-0.04, +0.02]\\
EEG & gain B & R3 hjorth & 6 & 0.09 & 0.377 & 0.343 & -0.034 [-0.06, -0.01]\\
EEG & connectivity C & R3 hjorth & 6 & 0.09 & 0.747 & 0.744 & -0.002 [-0.01, +0.01]\\
EEG & rate a & R2 aperiodic & 5 & 0.11 & 0.911 & 0.896 & -0.015 [-0.03, +0.00]\\
EEG & rate b & R2 aperiodic & 5 & 0.11 & 0.799 & 0.786 & -0.013 [-0.03, -0.00]\\
EEG & input mean & R3 hjorth & 6 & 0.09 & 0.574 & 0.552 & -0.021 [-0.03, -0.01]\\
EEG & input SD & R2 aperiodic & 5 & 0.11 & 0.848 & 0.854 & +0.006 [-0.01, +0.03]\\
\bottomrule
\end{longtable}
\endgroup